\RequirePackage[OT1]{fontenc}
\documentclass[conference]{IEEEtran}
\usepackage{times}
\usepackage[numbers]{natbib}
\usepackage{graphicx}
\graphicspath{{illustrations/}}
\usepackage{amsmath,amssymb}
\usepackage{booktabs}
\usepackage{xcolor}
\usepackage{tikz}
\usepackage{capt-of}
\usepackage{needspace}
\usepackage[bookmarks=true,hidelinks]{hyperref}

\usepackage{xspace}
\newcommand{\method}{HomeBody\xspace}

\hypersetup{
  pdftitle={\method: A Humanoid That Explores, Remembers, and Acts on Its Own},
  pdfauthor={Gio Huh, Cayden Gu, Takara E. Truong, Justin Gu, C. Karen Liu, Guy Tevet}
}

\title{\method: A Humanoid That Explores, Remembers, and Acts on Its Own}
\author{\IEEEauthorblockN{Gio Huh$^{1,2}$\quad Cayden Gu$^{1}$\quad Takara E. Truong$^{1}$\quad
    Justin Gu$^{1}$\quad C.~Karen Liu$^{1,\dagger}$\quad Guy Tevet$^{1,\dagger}$}
  \IEEEauthorblockA{$^{1}$\,Stanford University\qquad $^{2}$\,Caltech\qquad
    $^{\dagger}$\,Equal advising}
}

\newcommand{\HBteaser}{\vspace*{-15pt}\begin{center}
    \begin{minipage}{\textwidth}
      \centering
      \includegraphics[width=\textwidth,trim={15bp 9bp 15bp 9bp},clip]{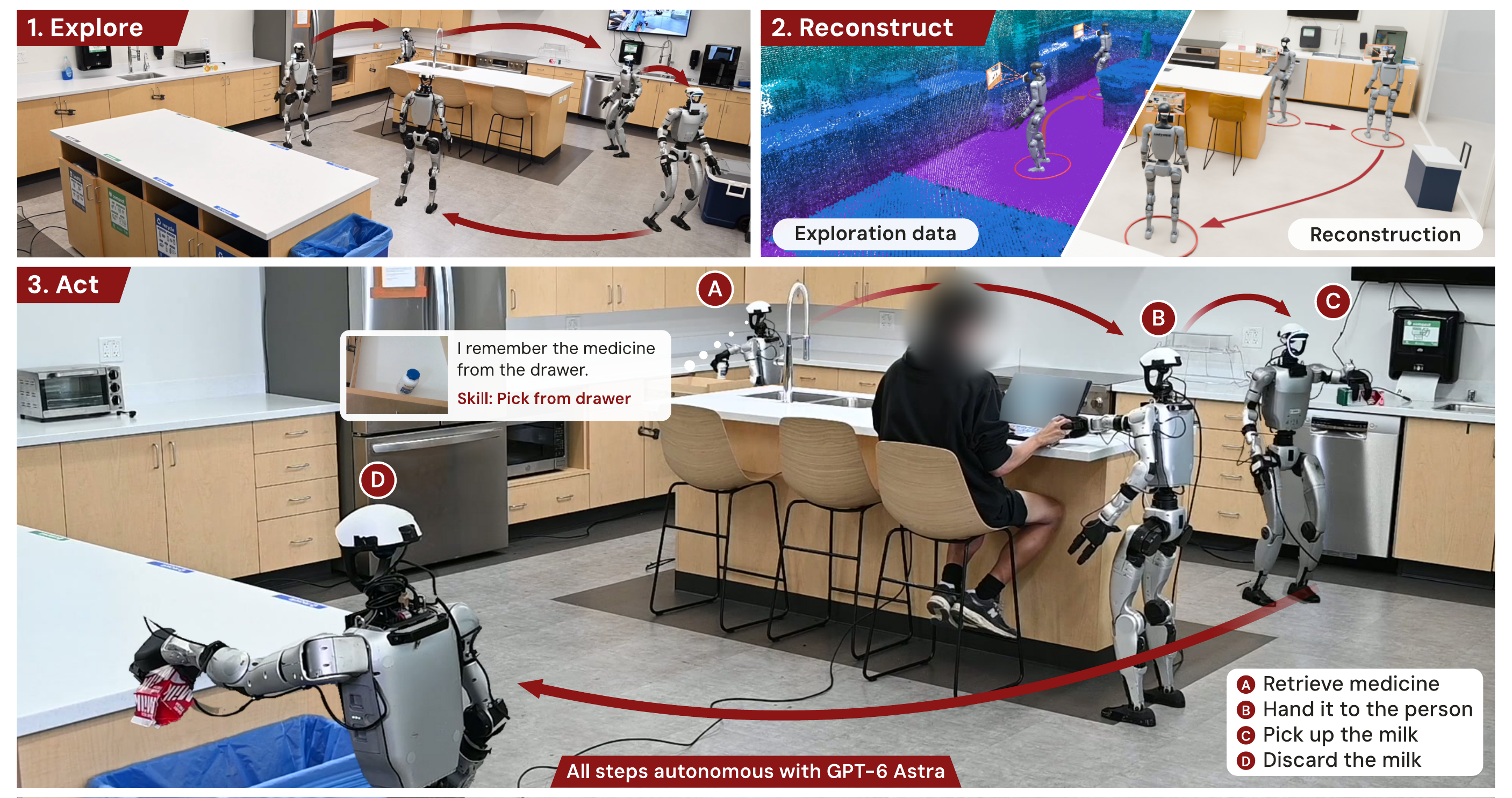}
      \par\vspace{-2pt}
      \setlength{\abovecaptionskip}{2pt}
      \captionof{figure}{\method enables an off-the-shelf vision-language model (VLM) to perform tasks
        in unfamiliar environments without additional policy training. Exploration and reconstruction provide spatial and semantic
        context for open-ended tasks at deployment.
        GPT-6 Astra plans all three stages \emph{autonomously}.}
      \label{fig:hero}
    \end{minipage}
  \end{center}
}

\IEEEoverridecommandlockouts
\IEEEaftertitletext{\HBteaser}
\makeatletter
\let\@IEEEfiguretopskipspace\relax
\makeatother
\begin{document}
\raggedbottom
\setlength{\textfloatsep}{8pt plus 2pt minus 2pt}
\setlength{\floatsep}{8pt plus 2pt minus 2pt}
\setlength{\dblfloatsep}{6pt plus 1pt minus 1pt}
\setlength{\dbltextfloatsep}{8pt plus 2pt minus 2pt}
\maketitle
\pagestyle{empty}
\thispagestyle{empty}

\begin{abstract}
    We introduce \method, a platform that enables humanoids to perform
    open-ended tasks in unfamiliar environments. Our method
    combines off-the-shelf frontier vision-language models (VLMs),
    self-collected scene context, and reusable robot skills to support
    generalization across tasks and environments without task-specific
    training or human intervention. \method acquires spatial and semantic
    context through autonomous exploration and reconstruction.
    It draws on this understanding across tasks, composing robot skills
    for each goal and adapting its plan through execution feedback.
    We demonstrate this approach on a Unitree G1 through real-world tasks
    ranging from retrieving medicine for a person to continuously tidying a kitchen.
    Our experiments show that combining spatial and semantic context improves
    task completion and that our method generalizes more effectively to
    diverse, multi-step tasks than a vision-language-action baseline.
    Evaluating various VLMs also reveals a trade-off between task performance and
    inference cost. We open-source \method so others can build on this platform
    to develop humanoids that explore unfamiliar environments and carry out
    open-ended tasks.
\end{abstract}

{\centering\small
  \vspace{3pt}Code and videos are available at
  \href{https://tml.stanford.edu/homebody/}{\textcolor[HTML]{8C1515}{\textbf{tml.stanford.edu/homebody}}}.\par}

\section{Introduction}

A central goal of humanoid robotics is to develop systems for complex everyday tasks in unfamiliar environments, such as homes, offices, and classrooms. These tasks require world knowledge and visual reasoning to understand the scene, planning to break a task into steps, and orchestration to select the right action at each step. The robot also needs context and memory specific to its environment, including the room layout, the locations of objects outside the current view, and changes observed during the task. Finally, the robot needs physical skills to carry out each step, such as walking to a cabinet, opening it, and grasping an object inside.

Prior work addresses different subsets of these requirements. Humanoid policies learn coordinated walking and manipulation from data~\cite{wei2026psi0,jiang2026wholebodyvla}, while navigation policies handle unfamiliar layouts with the narrower goal of reaching a destination~\cite{Wang_2026,Zhu_2026}. Some systems that plan from language rely on a prerecorded tour~\cite{pmlr-v270-xu25b} or a map of the environment~\cite{Shah_2025,yuan2025being0humanoidroboticagent} for navigation. Dynamic semantic memories also support exploration and object retrieval~\cite{Liu_2025}. The remaining challenge is to combine these capabilities on a humanoid that operates out of the box, acquiring its own scene context and sequencing skills for new tasks in unfamiliar environments.

Frontier vision-language models (VLMs) already have much of the world knowledge, visual reasoning, and planning ability needed for everyday tasks. They can infer where an object belongs from an indirect instruction~\cite{pmlr-v270-xu25b}, ground task-relevant targets in images~\cite{xue2026pointitout}, and select the next robot skill based on the outcome of the last one~\cite{Shah_2025,yuan2025being0humanoidroboticagent}.

\begin{figure*}[!t]
  \centering
  \includegraphics[width=\textwidth,trim={20bp 7bp 5bp 9bp},clip]{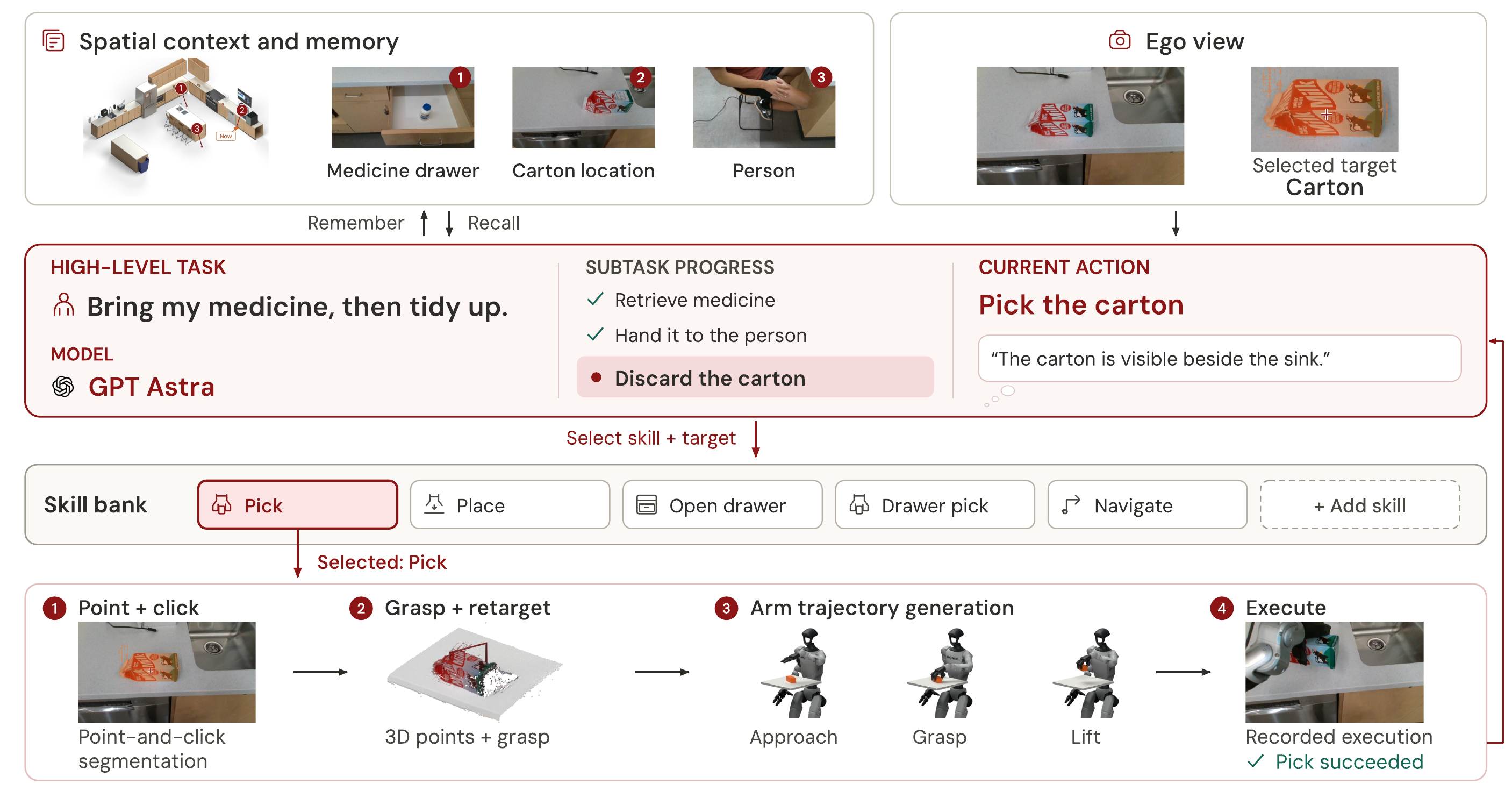}
  \caption{HomeBody architecture. The VLM uses scene context and observations
    to select skills and targets, then updates its plan from execution feedback.
    Its capabilities can grow as developers add or refine skills in the open-source, modular framework.}
  \label{fig:method}
\end{figure*}

To bring these capabilities together, we introduce \method, a platform that enables humanoids to fulfill open-ended requests in unfamiliar environments (Fig.~\ref{fig:method}).
Our method combines the reasoning of an off-the-shelf frontier VLM with reusable robot skills and self-collected scene context, including a map of the environment and scene memory.
\method builds both through autonomous exploration and reconstruction. The map captures the room layout, while scene memory links semantic descriptions of objects and landmarks to their locations on the map.
Together, these representations allow the VLM to reason about the environment and plan how to accomplish open-ended tasks.
At deployment, the VLM composes robot skills for each goal in a closed perception--action loop, adapting their targets and sequence through execution feedback.

We realize this approach on real-world hardware using a Unitree G1 humanoid. \method retrieves medicine for a person, continuously tidies a kitchen, delivers coffee to a lab meeting, and retrieves a finished 3D print using the same skills \emph{without task-specific training or human intervention}.

We study what enables our method to generalize across tasks and environments.
We find that combining the map and scene memory is important for completing tasks, with success in simulation dropping from 76\% with both inputs to at most 12\% with one or neither.
This finding motivates collecting both spatial and semantic context before deployment.
To build this context, we find complementary benefits from LiDAR-based SLAM for scene geometry and wide-FOV video for visual semantics.
Together, they yield the lowest reconstruction error among the four sensing configurations we evaluate.
With VLM reasoning and reusable robot skills, our method generalizes more effectively to diverse, multi-step tasks than a vision-language-action baseline.
Finally, to inform deployment within a given budget, we compare VLMs and find that Luna, Terra, Sonnet, and Astra lie on the cost--progress Pareto frontier (Fig.~\ref{fig:model-pareto}).

\section{Related Work}

\subsection{Humanoid Loco-Manipulation}

Whole-body teleoperation~\cite{pmlr-v270-fu25a,pmlr-v270-he25b,BenQ-RSS-25} enables demonstration collection for training humanoid vision-language-action (VLA) models~\cite{wei2026psi0,jiang2026wholebodyvla}. These models learn to coordinate locomotion and manipulation from images and language instructions. However, collecting humanoid demonstrations is expensive, and their coverage limits generalization to new tasks and environments. For example, $\Psi_0$~\cite{wei2026psi0} adapts its action expert to new tasks using humanoid demonstrations.

Learned systems such as $\Psi_0$ and VLK also separate action prediction from low-level control~\cite{wei2026psi0,wang2026vlk}. Recent advances in humanoid motion tracking~\cite{Liao_2026,liao2026supermimicscalinghumanoidwholebody} have led to general-purpose whole-body controllers that can follow a range of high-level commands, including target velocities and body poses~\cite{tessler2026metatronpromptablewholebodyexecution,Luo_2026}. Such controllers allow a high-level policy to specify the desired motion without reasoning about balance or joint-level control. We adopt this approach for navigation, combining AMO's velocity controller~\cite{li2025amo} with continuous localization using Super Odometry~\cite{zhao2021super} to reach target positions and orientations on the map.

\subsection{Visual and Spatial Memory}

Several VLAs, including $\pi_{0.7}$, condition their actions on past observations~\cite{shi2026memoryvla,torne2026memmultiscaleembodiedmemory,intelligence2026pi07steerablegeneralistrobotic}. MemER~\cite{ICLR2026_9da515b1} learns to retrieve task-relevant keyframes, while WholeBodyMem~\cite{chen2026memorygoalroleprehistory} selects frames based on changes in object visibility and position.

Returning to a previously seen object also requires knowing where to look. RAVEN~\cite{hu2026raven} indexes past views by pose and time, while 3D-Mem~\cite{Yang_2025_CVPR} links snapshots to the 3D locations of visible objects. When objects move, robots can update a 3D map~\cite{Liu_2025} or search both past observations and the current scene~\cite{Chen_2026}.

Some systems assume access to a prior survey of the environment. Mobility VLA~\cite{pmlr-v270-xu25b} builds a graph of viewpoints from a prerecorded tour. OK-Robot~\cite{Liu-RSS-24} builds a semantic map from a handheld scan. In \method, the humanoid collects its own observations through autonomous exploration. Like LiteReality-Agent~\cite{huang2026literealityagentagenticinteractable3d}, we use a coding agent for reconstruction. We express object locations and past viewpoints in the reconstruction's frame so the VLM can reason about spatial relationships and plan actions across the explored environment.

\subsection{Orchestrating Physical Skills with Foundation Models}

SayCan~\cite{pmlr-v205-ichter23a} combines a language model's estimate of how well a skill advances the task with a learned estimate of whether the robot can execute it. Other approaches ground plans in execution feedback~\cite{pmlr-v205-huang23c} or 3D scene graphs~\cite{pmlr-v229-rana23a}. Foundation models can also compose perception, planning, and control modules by generating programs~\cite{liang2023codeaspolicies,pmlr-v229-huang23b} or computation graphs~\cite{chen2026gap}. BUMBLE~\cite{Shah_2025} uses a VLM to select mobile manipulation skills and targets from annotated images, while Being-0~\cite{yuan2025being0humanoidroboticagent} trains a visual connector to translate high-level plans into humanoid skill calls.

Foundation models can instruct learned policies in natural language~\cite{pmlr-v267-shi25d}, monitor execution and recover from failures~\cite{chen2026volo,galanti2026addressingorchestrationgapgeneralist}, or directly command robot motions~\cite{bagherieh2026agenticmanipulationpolicies}. Studies examine how observations, tools, and intervention frequency affect task success~\cite{hu2026mattersorchestratingrobotpolicies,lai2026agenticroboticslargescalestudy,fang2026boundaryawarepolicylearningagentorchestrated}. On humanoids, HITCH~\cite{lu2026hitchteachingvisionlanguagemodel} fine-tunes a VLM to query 3D positions by pointing in camera images and issue whole-body commands.
Building on these orchestration methods, \method uses an off-the-shelf frontier VLM for skill selection and visual grounding, without task- or environment-specific fine-tuning. We integrate autonomous exploration and reconstruction to acquire scene context for open-ended humanoid tasks in unfamiliar environments.

\section{Method}
To enable humanoids to carry out open-ended tasks in unfamiliar
environments, \method operates in three autonomous stages: exploration,
scene reconstruction, and task execution (Fig.~\ref{fig:hero}).

The robot first explores its environment autonomously
(Sec.~\ref{sec:exploration}). \method then reconstructs the scene
from the robot's observations (Sec.~\ref{sec:real2sim}).
The resulting map captures the layout, and scene memory links
objects and landmarks to their locations.

At deployment (Sec.~\ref{sec:deployment}), a frontier VLM uses this
context to translate a natural language instruction into a sequence
of robot skills (Sec.~\ref{app:skills}), adapting its plan based on
each skill's outcome (Fig.~\ref{fig:method}).
Appendix~\ref{app:hardware} describes the hardware setup, and
Appendix~\ref{app:extending} explains how to add new skills.

\subsection{Exploration}
\label{sec:exploration}
Deployed in a new scene, \method first explores the environment to
build a static digital twin that serves as the basis for its spatial
and semantic memory. To this end, a frontier VLM directs an autonomous
exploration session to capture the scene's geometry and visual semantics.

After the user specifies the robot's intended role, the VLM uses
egocentric views, the robot position, and a LiDAR
occupancy map to select the next target position. A navigation planner
then generates a path to that position. Throughout exploration, the
VLM reasons over past egocentric views and the outcomes of previous
actions to determine which areas remain unexplored. It concludes the
session when it judges that the collected observations provide
sufficient coverage for reconstruction.

During exploration, \method records wide-angle iPhone video at
$0.5\times$, LiDAR--inertial SLAM data,
robot poses, and joint states. These complementary observations
provide the geometric and visual information needed to reconstruct
the environment (Sec.~\ref{sec:real2sim}).

\subsection{Real2Sim Reconstruction}
\label{sec:real2sim}
\begin{figure*}[!t]
  \centering
  \setlength{\abovecaptionskip}{3pt}
  \includegraphics[width=\textwidth,trim={33bp 4bp 45bp 8bp},clip]{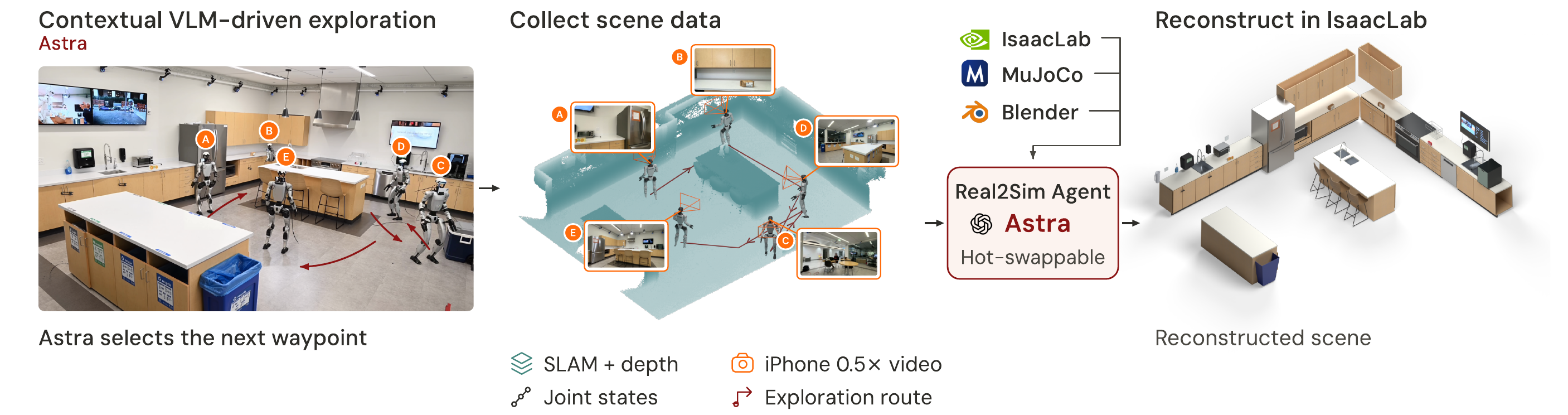}
  \caption{\textbf{Real2Sim pipeline.} Autonomous exploration collects images and LiDAR scans for a Real2Sim agent to reconstruct the environment.}
  \label{fig:real2sim-pipeline}
\end{figure*}

From the data collected during exploration, \method reconstructs the
environment to provide spatial and semantic context for task planning
(Fig.~\ref{fig:real2sim-pipeline}).
A Real2Sim coding agent powered by GPT-6
Astra builds the scene using Isaac Lab~\citep{mittal2025isaaclab},
Blender, and MuJoCo~\citep{todorov2012mujoco}. It first fits the room's
layout and scale to the LiDAR--inertial SLAM geometry, then uses RGB
views to identify objects and reconstruct their appearance. The agent
refines the scene by comparing renderings with recorded images
and geometry with LiDAR scans.

From this scene, \method generates collision geometry and a map
and associates object descriptions with locations. The reconstructed
scene serves a second purpose. It provides a low-cost way to test
individual skills and full task sequences in simulation before
real-world deployment, allowing developers to identify which skills
to adapt and which new skills to add.

\begingroup
\definecolor{hbred}{HTML}{8C1515}
\newcommand{\hbtitle}[1]{{\normalfont\scriptsize #1}}
\newcommand{\hblabel}[1]{\makebox[.326\linewidth]{\hbtitle{#1}}}
\newcommand{\hbview}[2]{\begin{tikzpicture}[x=.326\linewidth,y=.183375\linewidth,inner sep=0pt]
    \clip (0,0) rectangle (1,1);
    \node at (.5,.5) {#1};
    \begin{scope}
      \clip (0,0)--(.35,0)--(.65,1)--(0,1)--cycle;
      \node at (.5,.5) {#2};
    \end{scope}
    \draw[white,line width=0.85pt] (.35,0)--(.65,1);
  \end{tikzpicture}}

In Fig.~\ref{fig:app-views}, we show qualitative examples from
\method's exploration of a kitchen, pairing each camera view with
the corresponding view in the reconstructed scene.

\begin{figure}[!ht]
  \centering
  \hblabel{Kitchen island}\hfill\hblabel{Refrigerator wall}\hfill\hblabel{Counter and bin}\par\smallskip
  \hbview{\includegraphics[width=.326\linewidth]{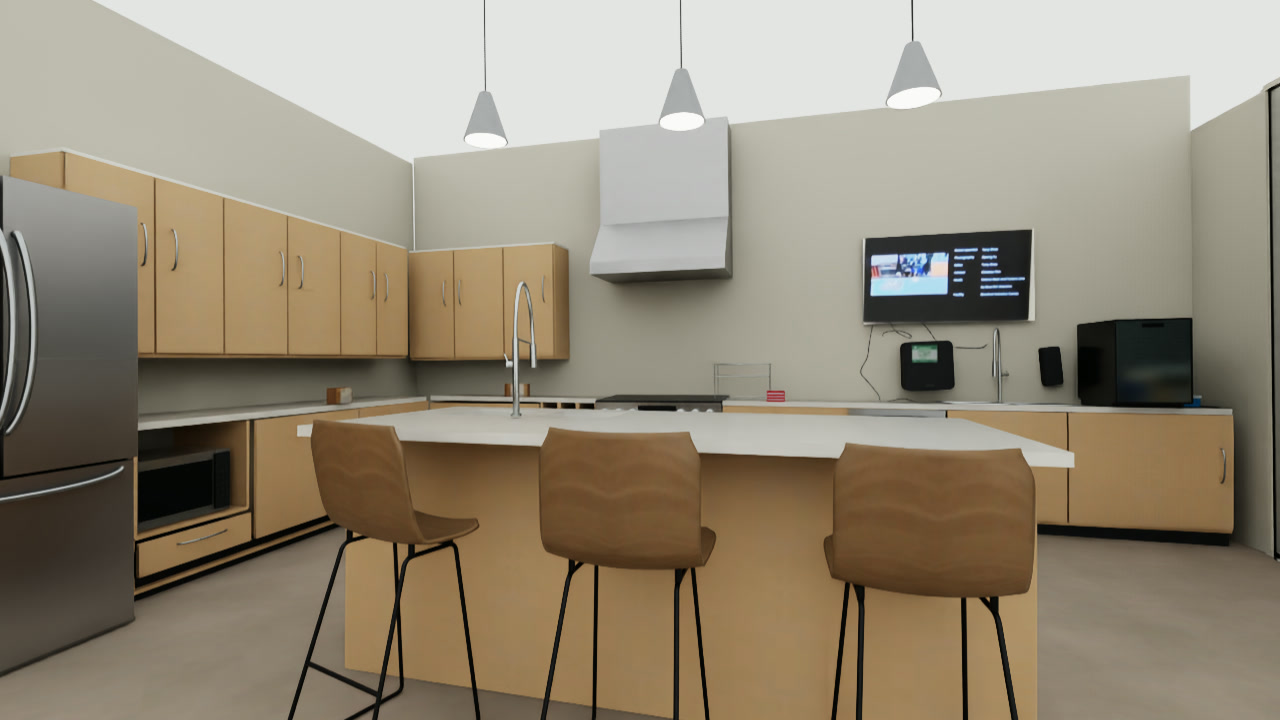}}
    {\includegraphics[width=.326\linewidth]{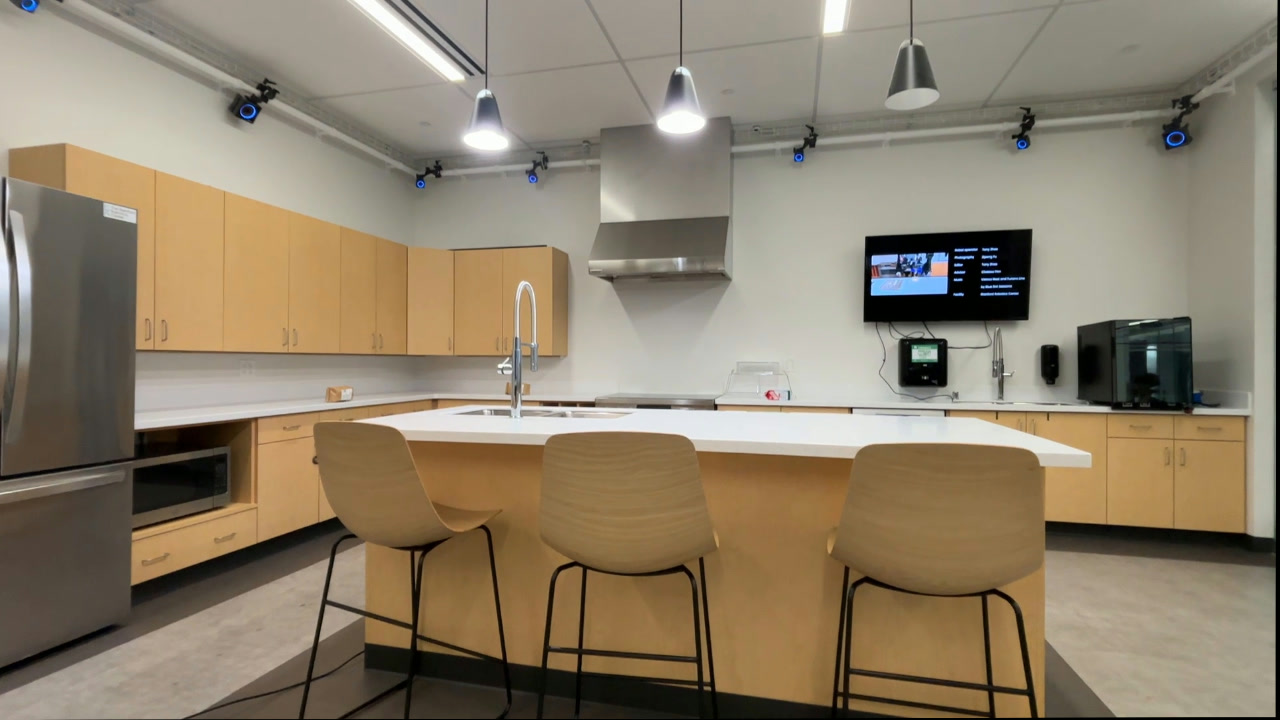}}\hfill\hbview{\includegraphics[width=.326\linewidth]{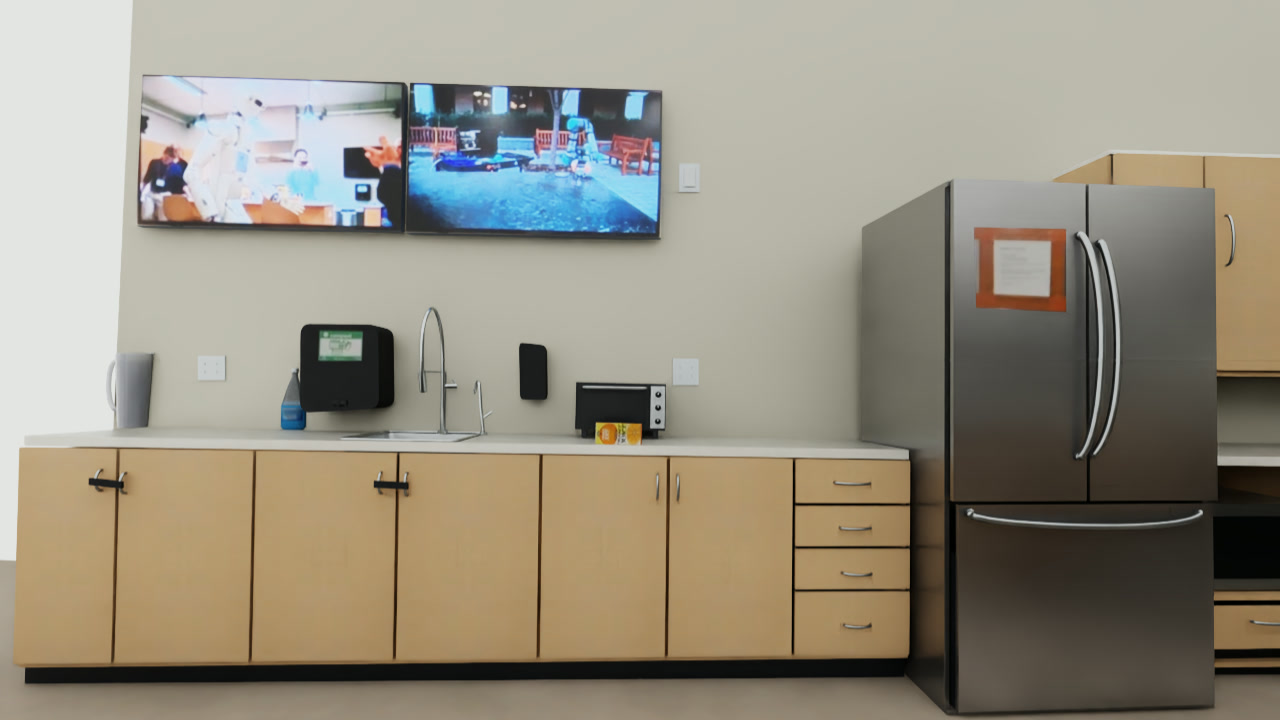}}
    {\includegraphics[width=.326\linewidth]{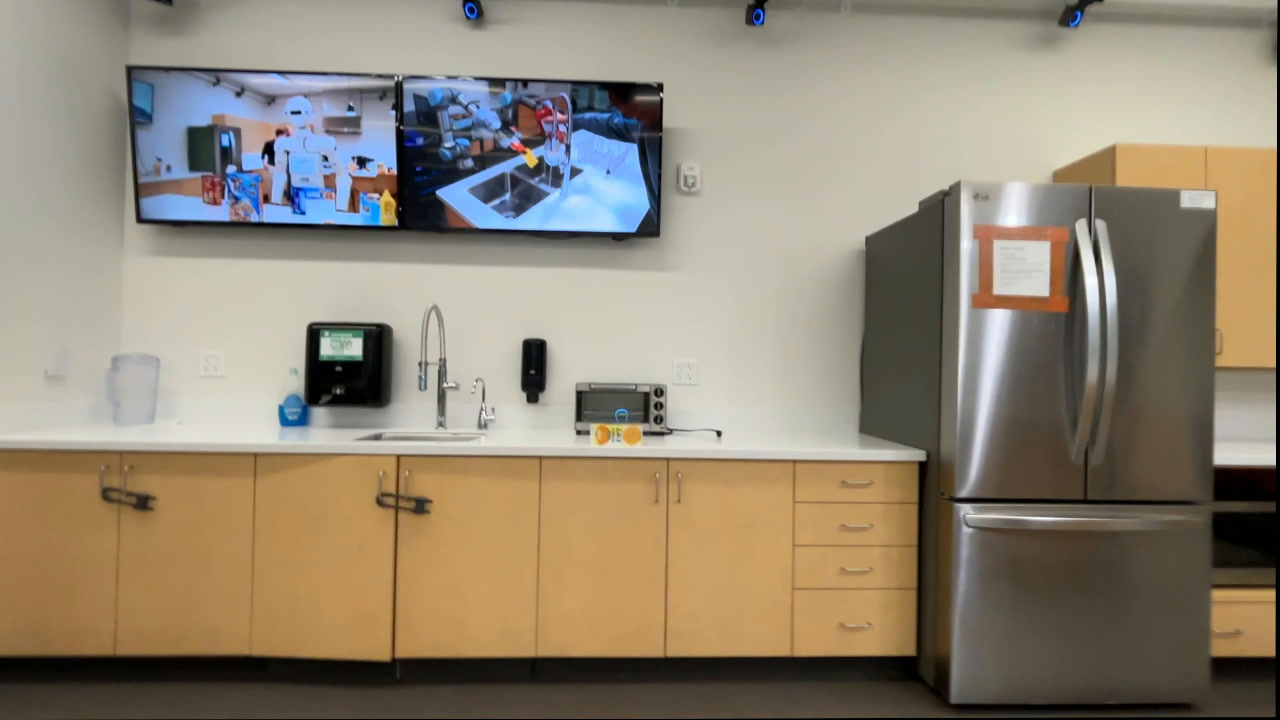}}\hfill\hbview{\includegraphics[width=.326\linewidth]{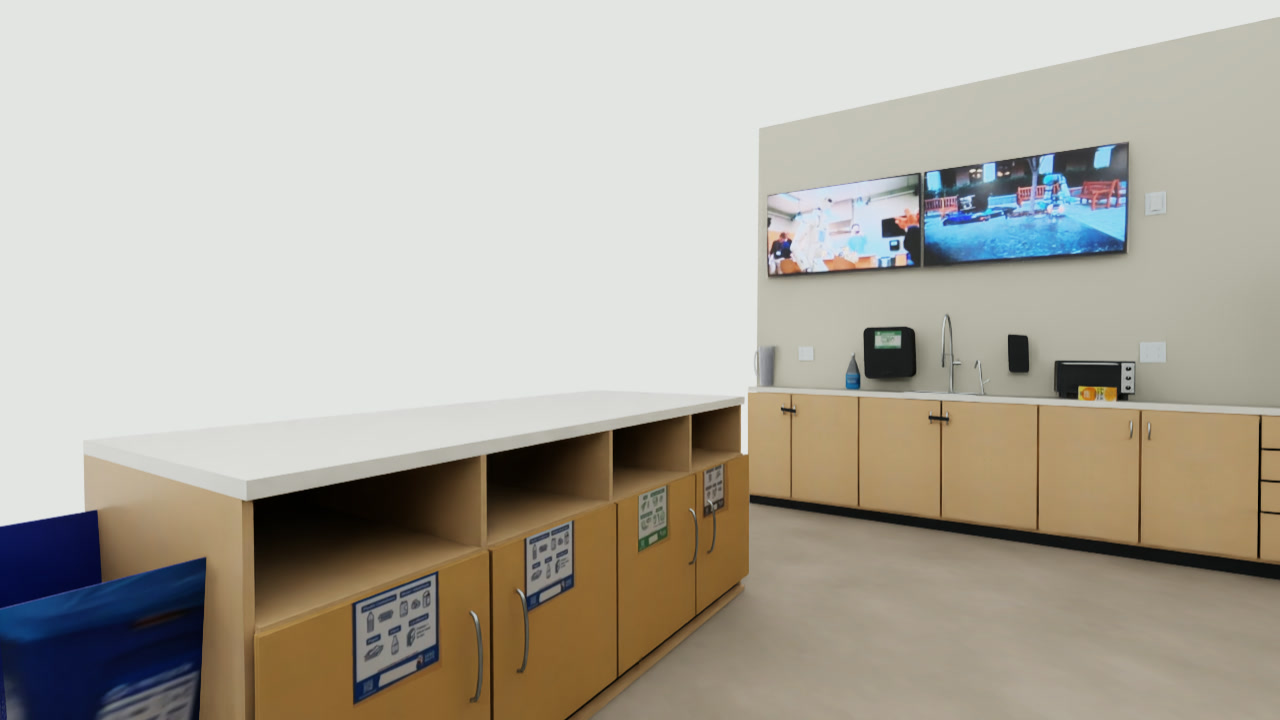}}
    {\includegraphics[width=.326\linewidth]{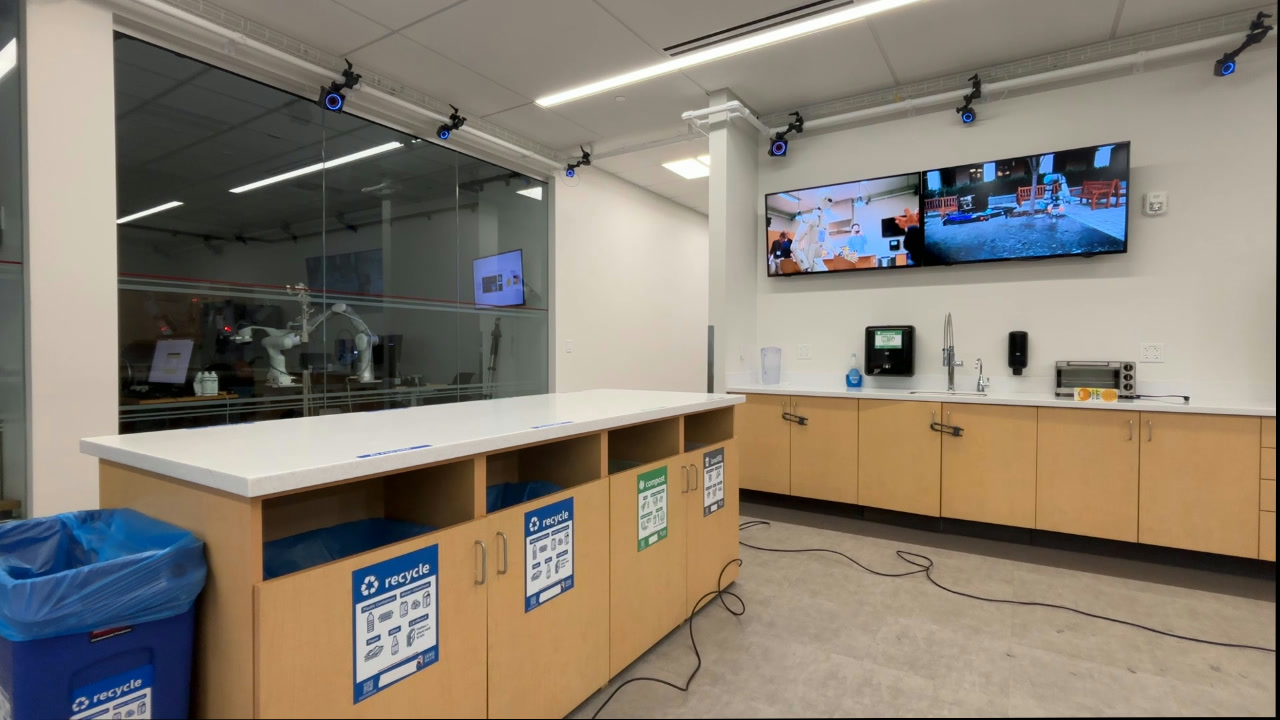}}
  \caption{
  \textbf{\method Real2Sim results.}
  Each diagonal pairs a G1 camera view from exploration (left) with the corresponding view in simulation (right).}
  \label{fig:app-views}
\end{figure}

\endgroup

\subsection{Deployment}
\label{sec:deployment}
At deployment, \method uses the reconstructed scene and an extensible
library of reusable robot skills to carry out open-ended tasks specified in natural language.
A frontier VLM serves as a \emph{robot-use agent}~\citep{isola2026robotuse},
calling one skill at a time in a closed loop (Fig.~\ref{fig:method}).

\method's \emph{spatial memory} consists of scene memory and visual
keyframes in the reconstruction's frame. Scene memory links descriptions
of objects and landmarks to their locations. Each keyframe pairs an
image and description with the robot's position and heading at capture.
The VLM retrieves the views closest to a given position and heading
to reason about spatial and semantic relationships beyond its current
egocentric view.

At each step $t$, the map $m_t$ shows the robot position.
Live observations $o_t$ include egocentric RGB-D, a local top-down
projection, robot pose, and hand status. The scene and execution
context $h_t$ combines scene memory and retrieved keyframes with
recent skill calls and outcomes.

The skill library $\mathcal{S}=\{s^{(1)},\ldots,s^{(K)}\}$ describes
each skill's inputs and outcomes. Given the user's instruction $r$,
the VLM selects a skill $s_t\in\mathcal{S}$ and its parameters $p_t$
according to
\begin{equation}
  (s_t,p_t) = \pi_{\mathrm{VLM}}(r,m_t,o_t,h_t;\mathcal{S}).
\end{equation}
After each skill, the VLM uses the outcome and new observations
to decide whether to continue or revise its plan.

\subsection{Skill Library}
\label{app:skills}
\begin{figure*}[!tp]
  \centering
  \begingroup
  \definecolor{hbred}{HTML}{8C1515}
  \setlength{\abovecaptionskip}{3.5pt}
\colorlet{hbBorder}{hbred!24!white}
\definecolor{hbInk}{HTML}{302D29}
\definecolor{hbOK}{HTML}{36695F}
\newcommand{\hbmap}[1]{\begin{tikzpicture}[x=.052pt,y=-.052pt,scale=.93,transform shape,inner sep=0pt]
  \node[anchor=north west] at (0,0) {\includegraphics[width=49.92pt]{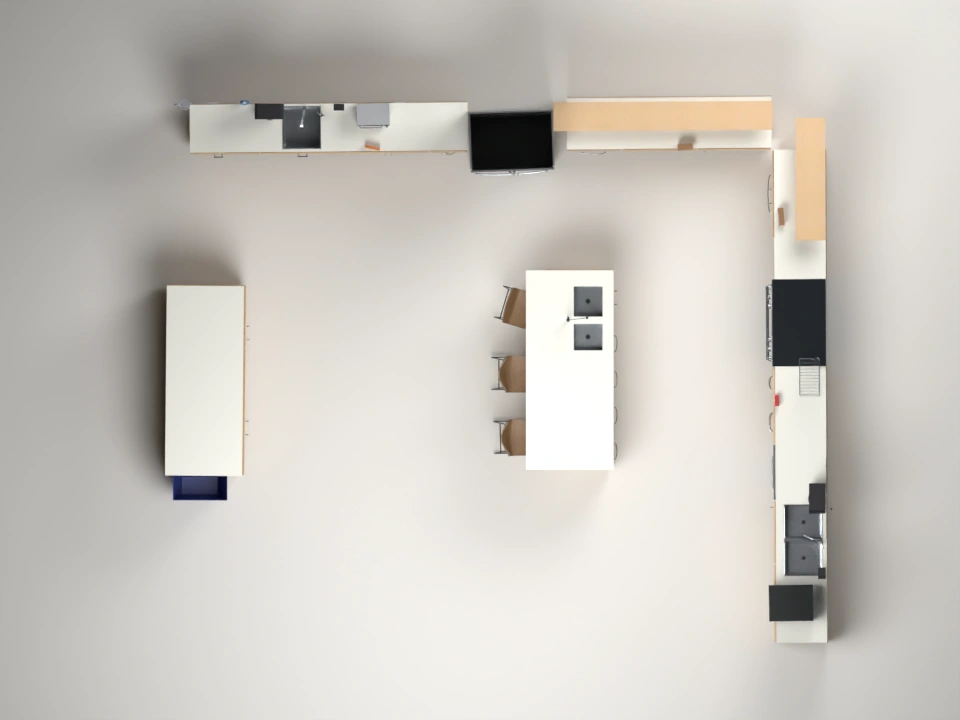}};
  \ifnum#1=2
    \draw[hbred,line width=.9pt,line join=round]
      (734,511)--(645,576)--(641,578)--(621,567)--(513,549)--(403,532)
      --(399,532)--(362,556)--(324,580)--(298,597)--(236,604)--(236,538);
    \filldraw[fill=white,draw=hbred,line width=.7pt] (734,511) circle[radius=1.6pt];
  \fi
  \filldraw[fill=hbred,draw=white,line width=.5pt] (236,538) circle[radius=1.55pt];
  \node[anchor=south west,text=hbred,font=\sffamily\bfseries\tiny,scale=.98] at (288,506) {Goal};
  \end{tikzpicture}}
\newcommand{\hbmotion}{\begin{tikzpicture}[x=1pt,y=-1pt,inner sep=0pt,font=\sffamily\scriptsize,text=hbInk]
    \foreach \y/\word/\value/\len in {0/Fwd/0.52/26,12/Side/{-0.08}/-5,24/Turn/0.00/0}{
      \node[anchor=west,scale=.94] at (0,\y) {\word};
      \node[anchor=east,scale=.94] at (85,\y) {\value};
      \draw[line width=1.5pt,black!10,line cap=round] (0,\y+5)--(85,\y+5);
      \draw[line width=1.5pt,hbred,line cap=round] (42.5,\y+5)--(42.5+\len,\y+5);
    }
  \end{tikzpicture}}
\newcommand{\hbstep}[5][]{\def\hbstart{\ifcase#2\or12\or129\or236\or424\fi}\if\relax\detokenize{#1}\relax\else\def\hbstart{#1}\fi
  \def\hbcenter{\ifcase#2\or52\or169\or313\or464\fi}\node[circle,fill=hbred,minimum size=8pt,text=white,font=\sffamily\scriptsize] at (\hbstart,7.3) {#2};
  \node[anchor=west,font=\sffamily\footnotesize] at (\hbstart+7,7.3) {#3};
  \node (hbvisual#2) at (\hbcenter,30.9) {#4};
  \node[font=\sffamily\scriptsize,align=center] at (\hbcenter,55) {#5};}
\newcommand{\hbpanel}[4]{\noindent\begin{tikzpicture}[x=\dimexpr\linewidth/516\relax,y=-.95pt,inner sep=0pt,outer sep=0pt,text=hbInk]
    \draw[rounded corners=4pt,hbBorder,line width=.5pt] (.4,-2.5) rectangle (515.6,61.6);
    \node[anchor=west,fill=white,inner xsep=3pt,text=hbred,font=\sffamily\bfseries\small,
          text height=6.4pt,text depth=1.6pt] at (7,-1.8) {#1};
    #2
    #3
    \hbstep{4}{Execute}{#4}{\textcolor{hbOK}{{\footnotesize$\checkmark$} Recorded execution}}
    \foreach \from/\to in {1/2,2/3,3/4}{
      \path (hbvisual\from.east) --
        coordinate[midway] (hblink\from) (hbvisual\to.west);
      \draw[->,>=stealth,line width=.65pt,line cap=round,hbInk]
        ([xshift=-10pt]hblink\from)--([xshift=10pt]hblink\from);
    }
  \end{tikzpicture}\par}
\hbpanel{Pick}
  {\hbstep{1}{Point + click}{\includegraphics[width=79pt,height=35pt,keepaspectratio]{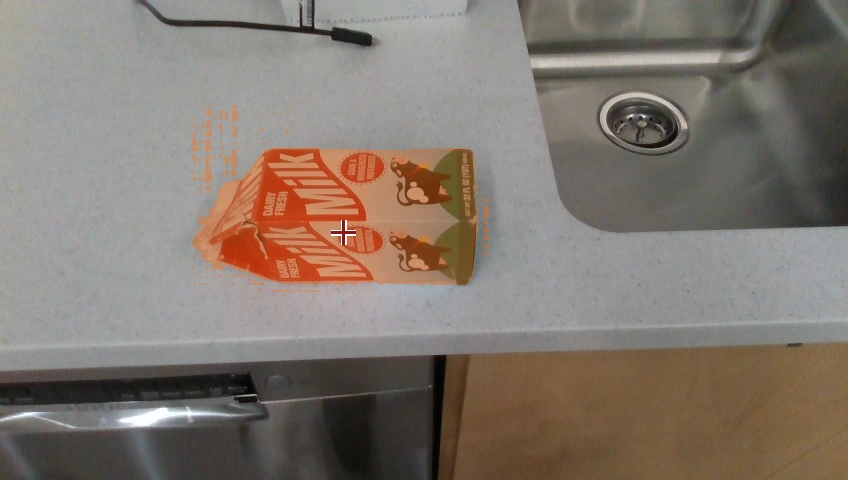}}{Segment the carton}
   \hbstep{2}{Retarget}{\includegraphics[width=80pt,height=35.5pt,keepaspectratio]{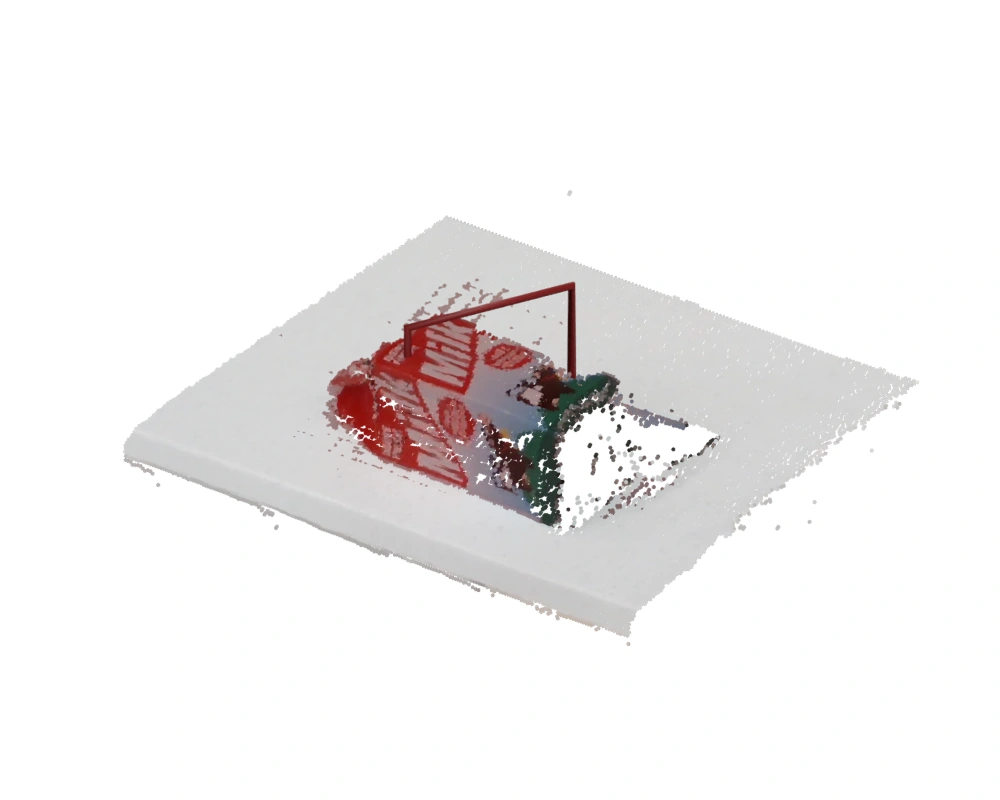}}{3D points + grasp}}
  {\hbstep{3}{Arm motion}{\makebox[154pt]{\includegraphics[height=34pt]{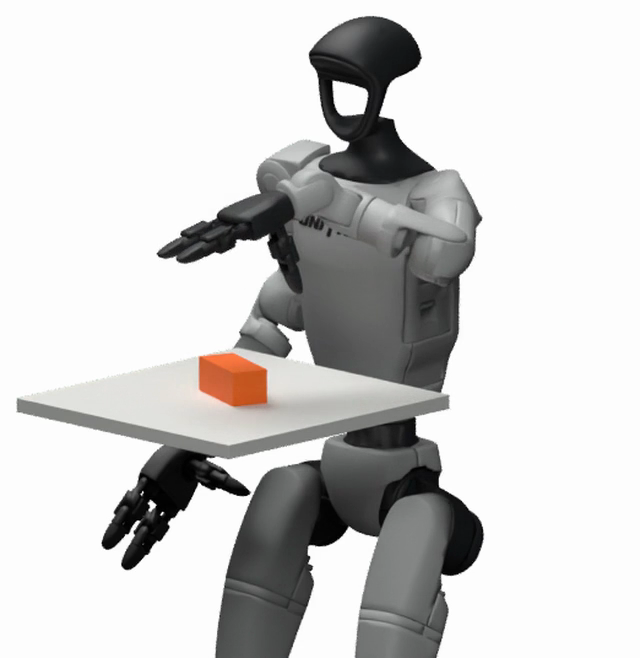}\hfill
     \includegraphics[height=34pt]{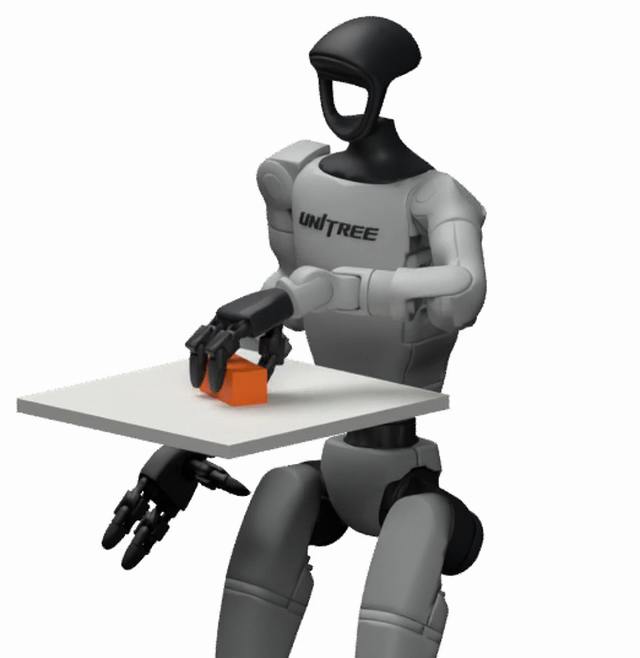}\hfill
     \includegraphics[height=34pt]{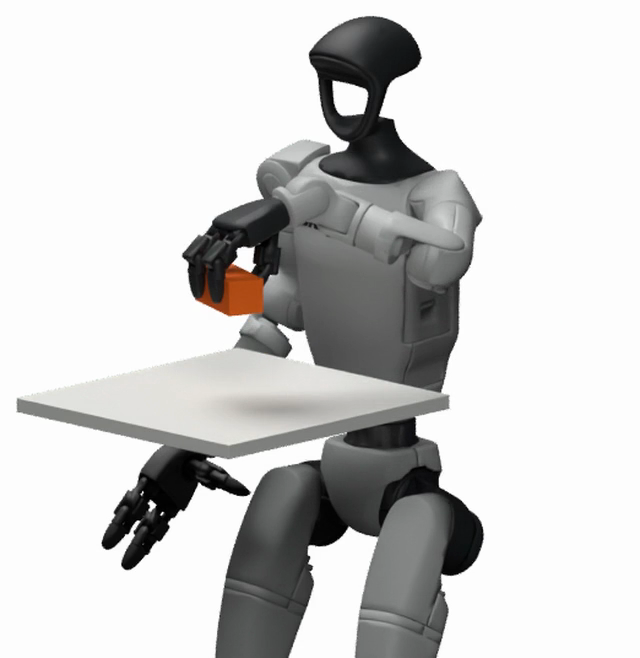}}}{Spline + inverse kinematics}}
  {\includegraphics[width=79pt,height=35pt,keepaspectratio]{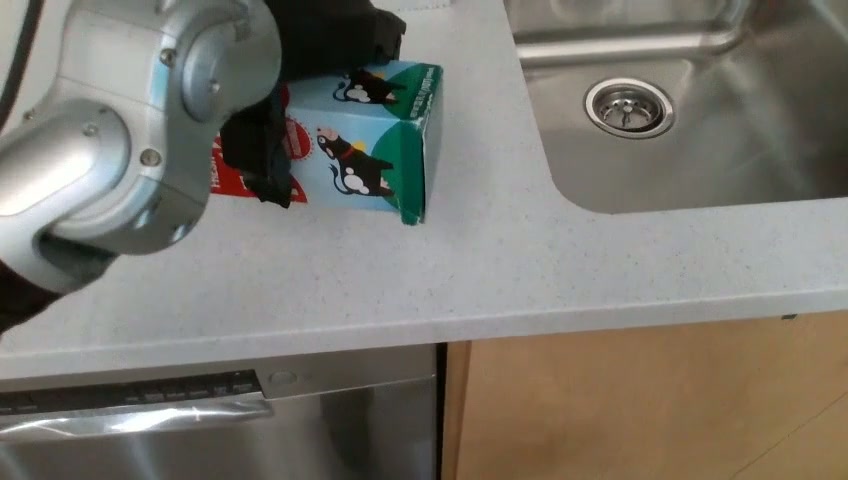}}
\vspace{5.5pt}
\hbpanel{Place}
  {\hbstep{1}{Observe}{\includegraphics[width=79pt,height=35pt,keepaspectratio]{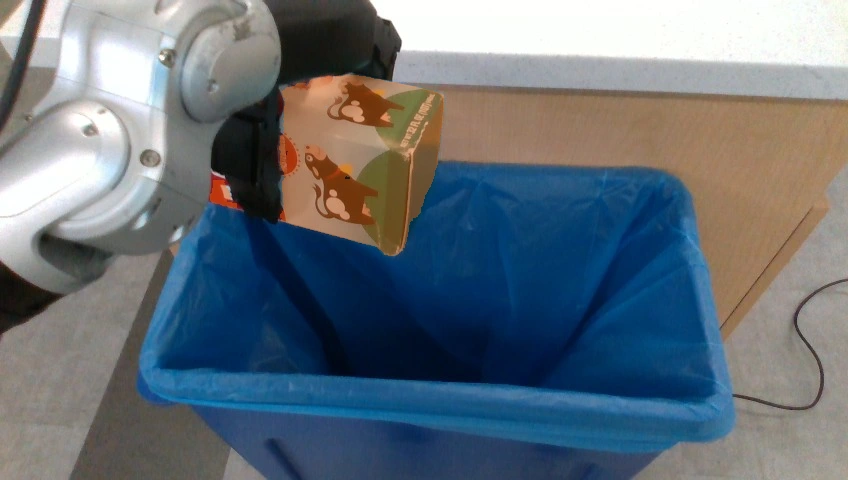}}{Held object + bin}
   \hbstep{2}{Set target}{\includegraphics[width=80pt,height=35.5pt,keepaspectratio]{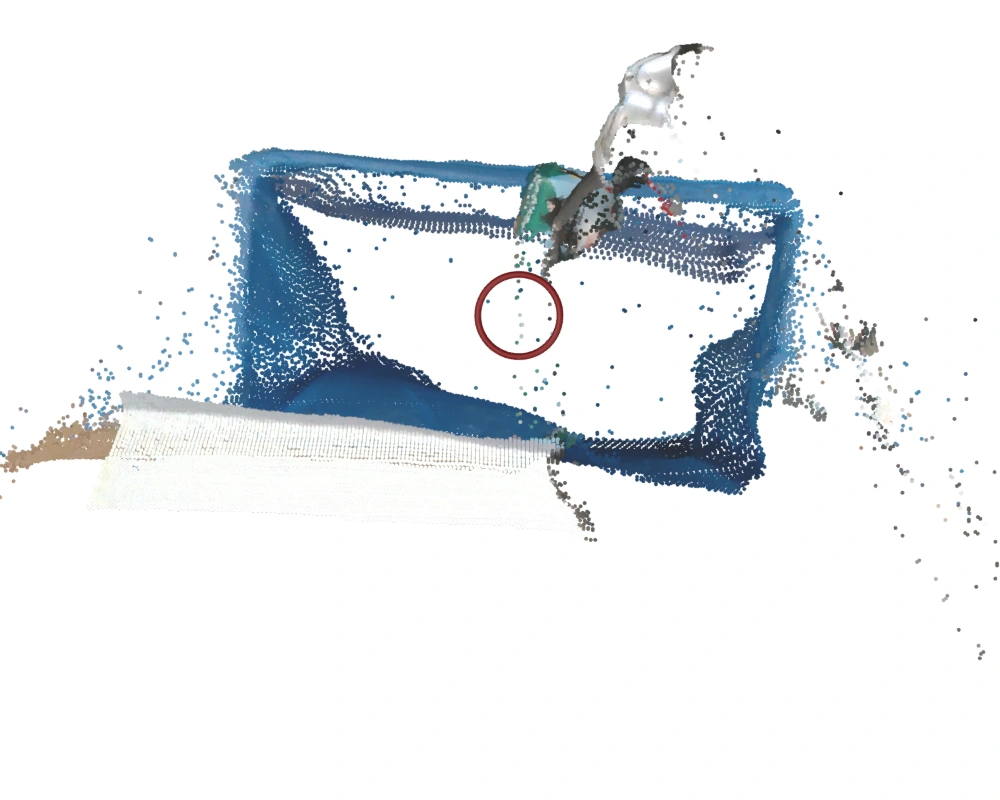}}{3D points + release point}}
  {\hbstep{3}{Arm motion}{\makebox[154pt]{\includegraphics[height=34pt]{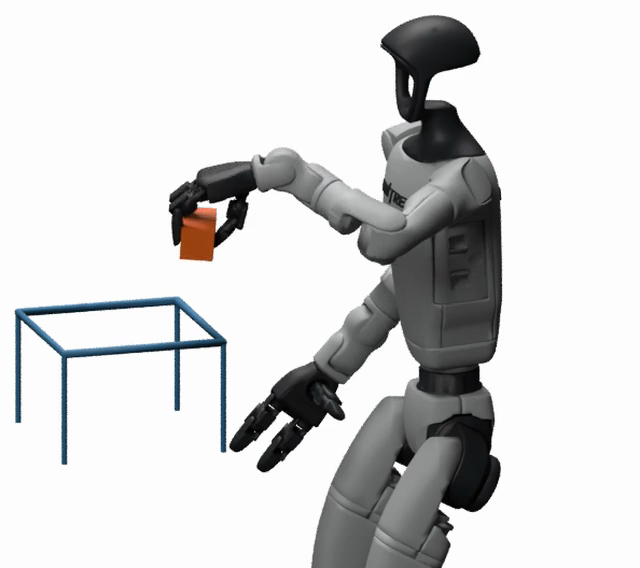}\hfill
     \includegraphics[height=34pt]{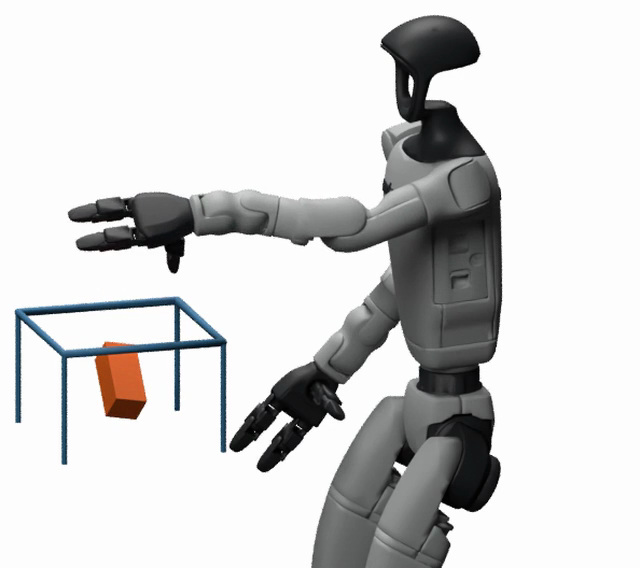}\hfill
     \includegraphics[height=34pt]{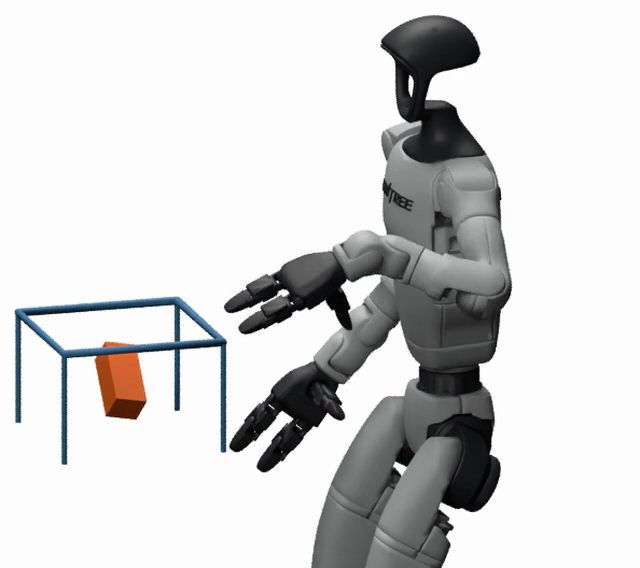}}}{Carry, release, retract}}
  {\includegraphics[width=79pt,height=35pt,keepaspectratio]{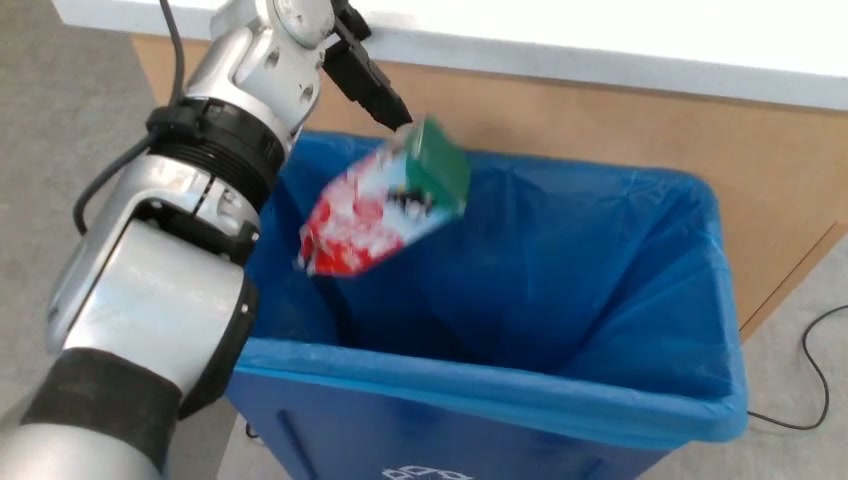}}
\vspace{5.5pt}
\hbpanel{Open drawer}
  {\hbstep{1}{Point + click}{\includegraphics[width=79pt,height=35pt,keepaspectratio]{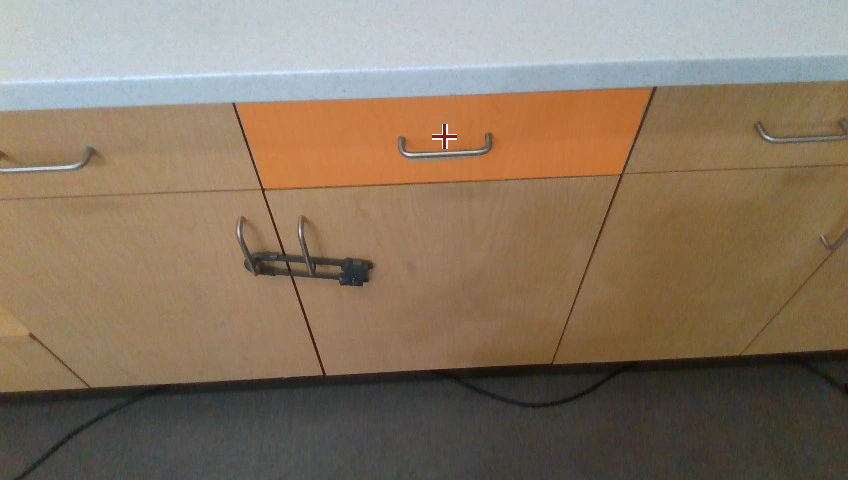}}{Segment the drawer}
   \hbstep{2}{Align}{\includegraphics[width=80pt,height=35.5pt,keepaspectratio]{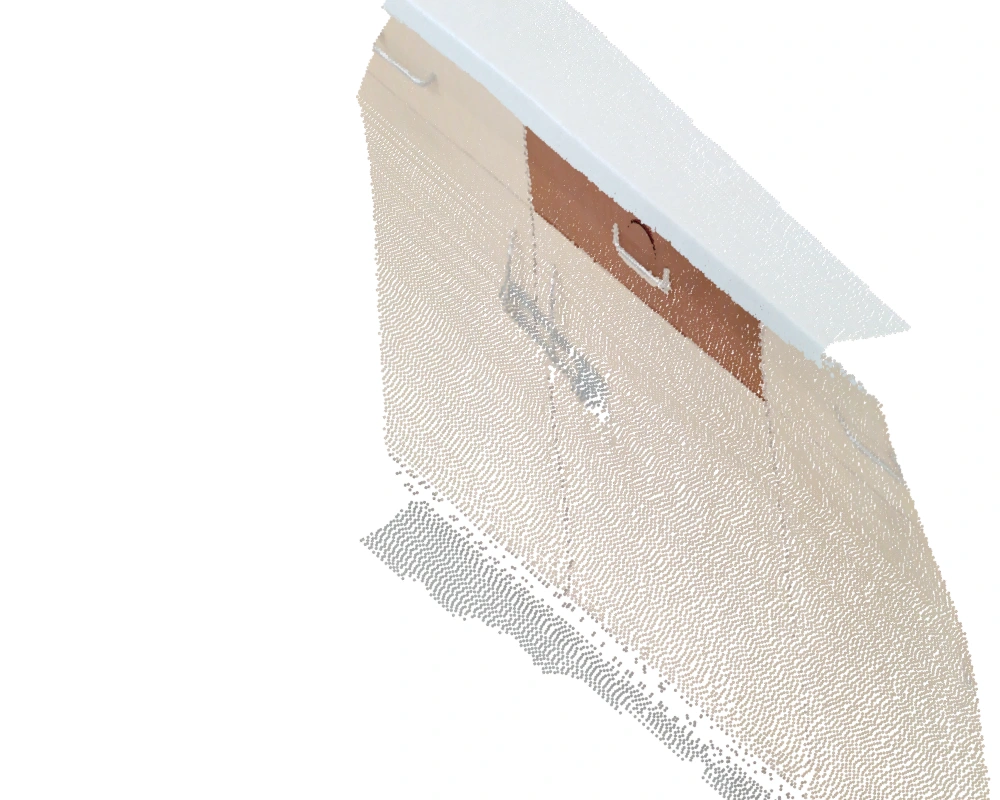}}{Locate handle in 3D}}
  {\hbstep{3}{Pull}{\makebox[154pt]{\includegraphics[height=34pt]{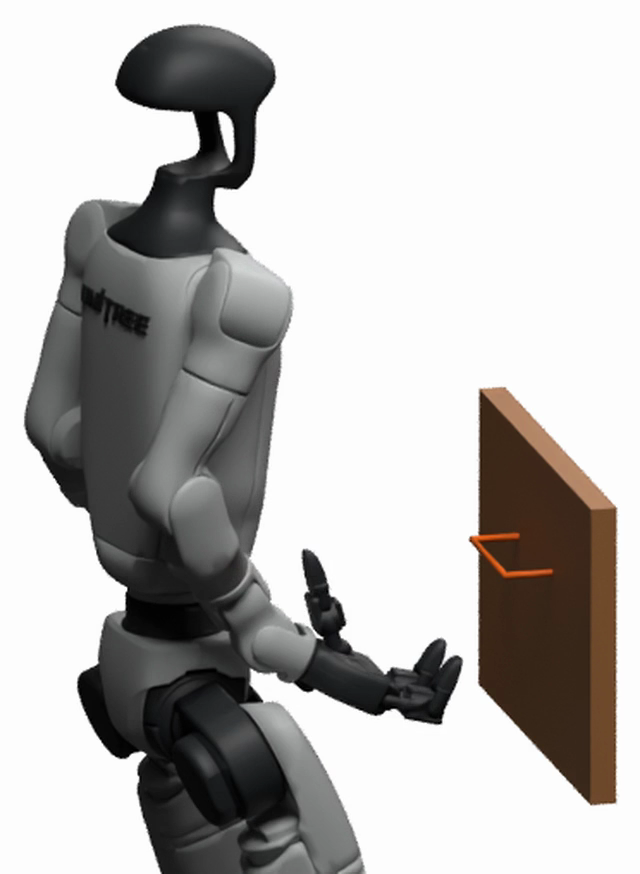}\hfill
     \includegraphics[height=34pt]{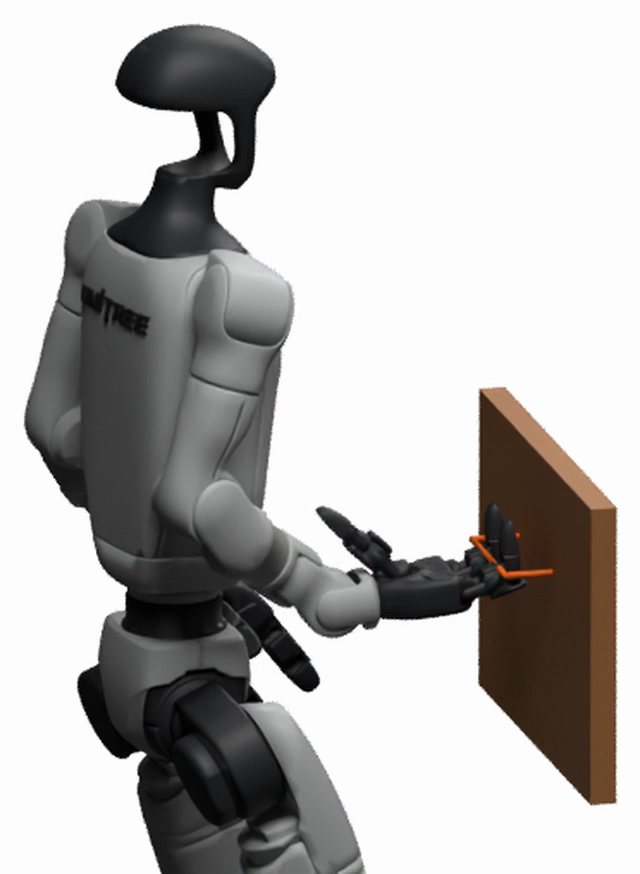}\hfill
     \includegraphics[height=34pt]{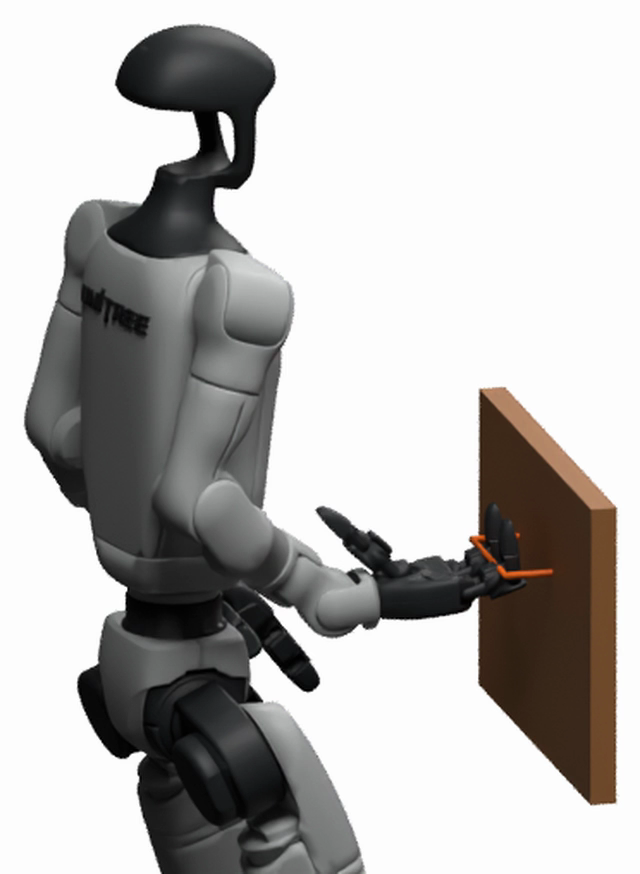}}}{Hook handle, step back}}
  {\includegraphics[width=79pt,height=35pt,keepaspectratio]{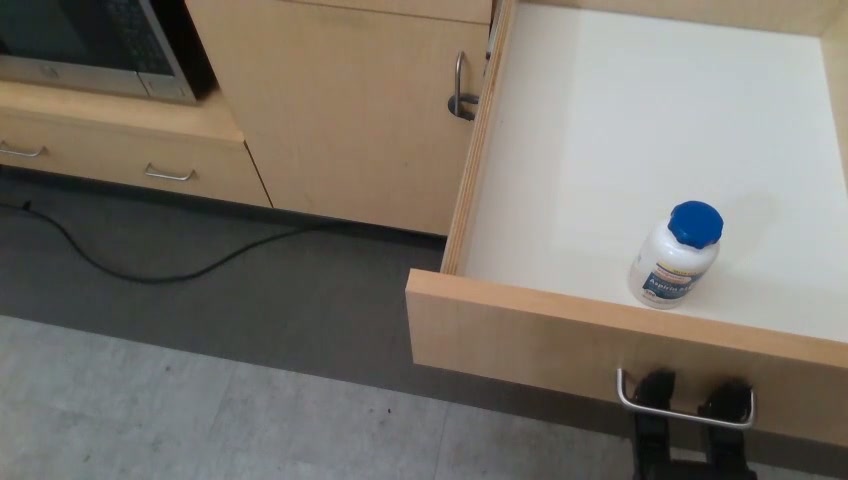}}
\vspace{5.5pt}
\hbpanel{Pick from drawer}
  {\hbstep{1}{Point + click}{\includegraphics[width=79pt,height=35pt,keepaspectratio]{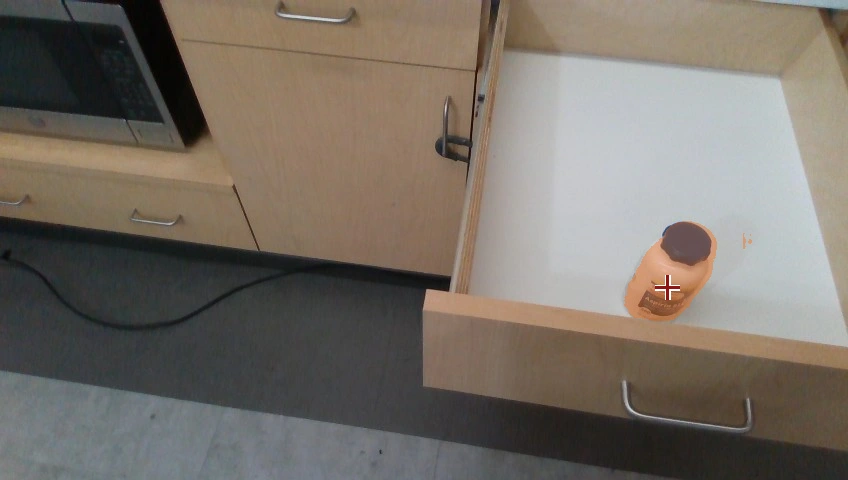}}{Segment the bottle}
   \hbstep{2}{Approach}{\includegraphics[width=80pt,height=35.5pt,keepaspectratio]{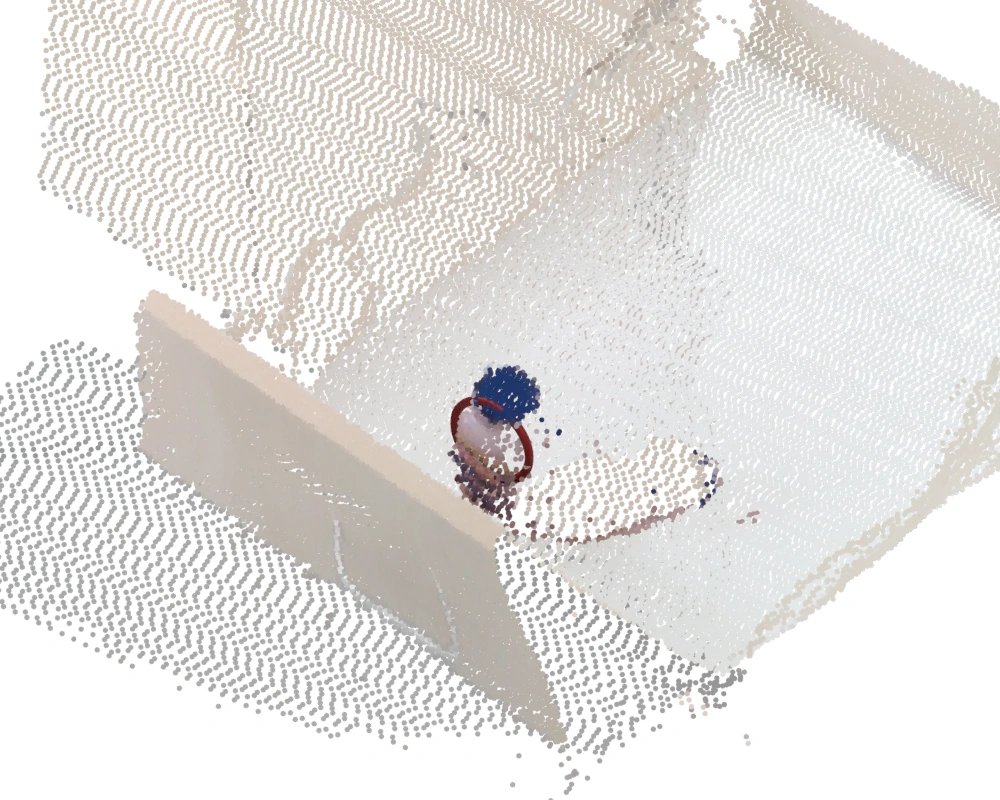}}{Clear the drawer edge}}
  {\hbstep{3}{Arm motion}{\makebox[154pt]{\includegraphics[height=34pt]{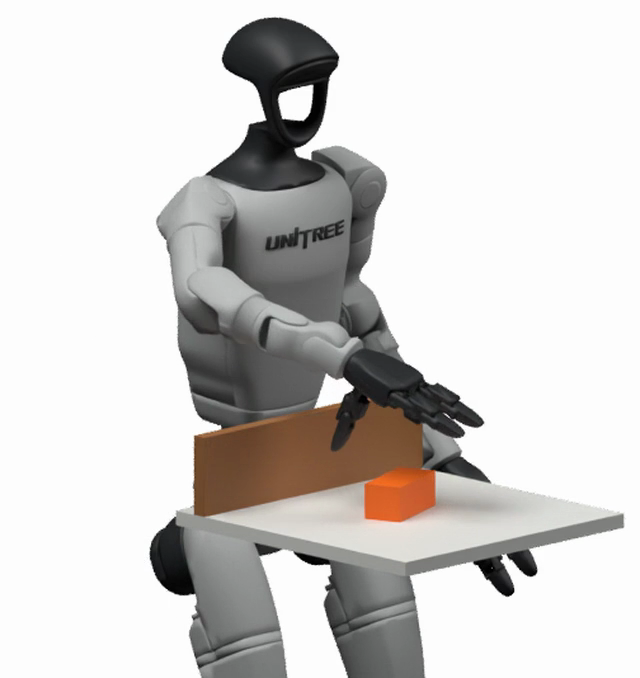}\hfill
     \includegraphics[height=34pt]{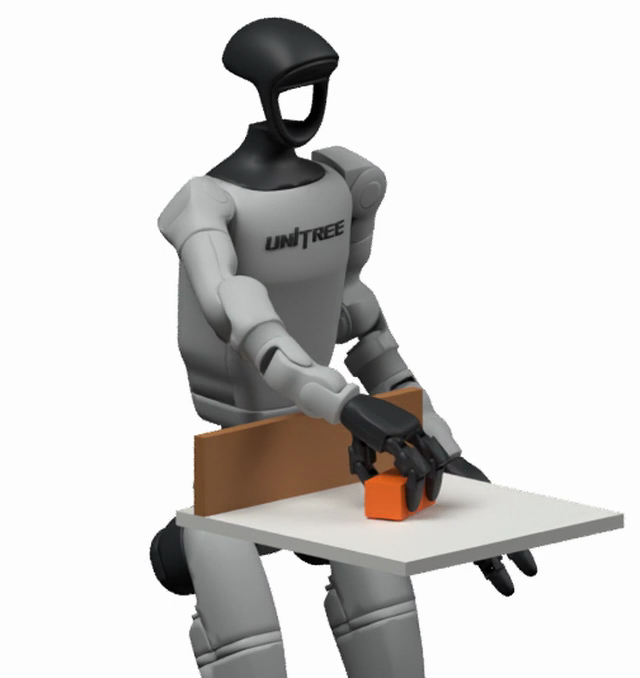}\hfill
     \includegraphics[height=34pt]{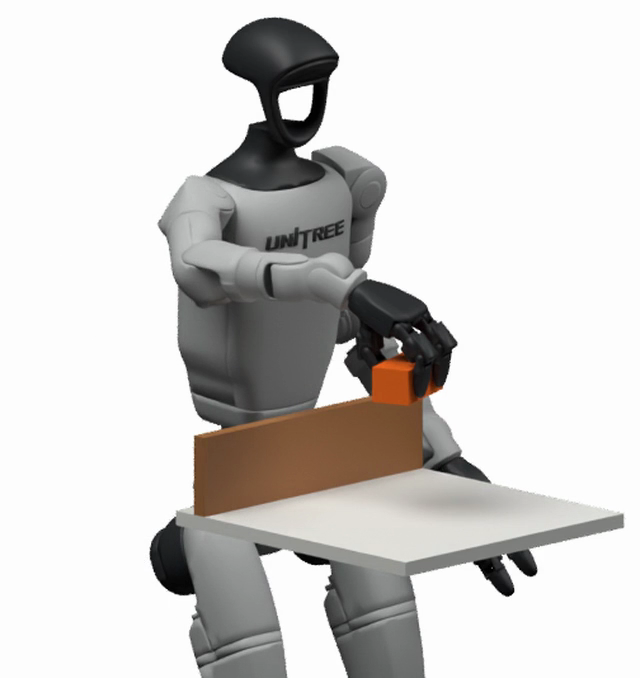}}}{Reach, close, lift}}
  {\includegraphics[width=79pt,height=35pt,keepaspectratio]{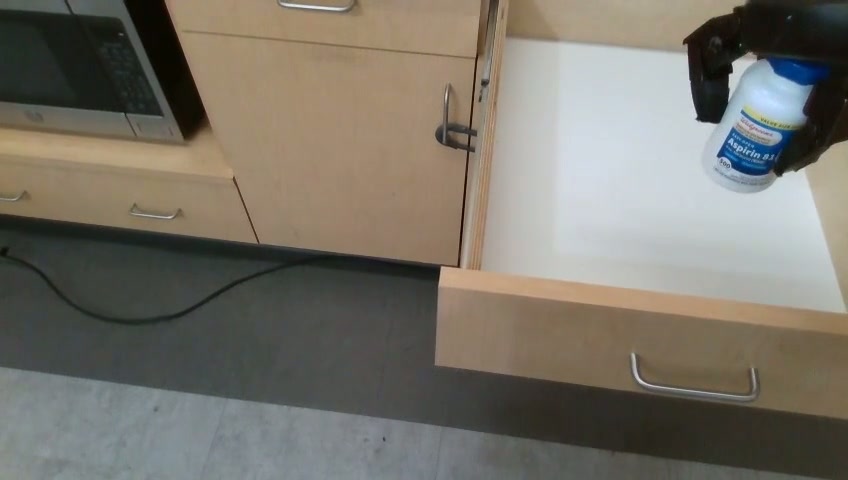}}
\vspace{5.5pt}
\hbpanel{Navigate}
  {\hbstep{1}{Set goal}{\hbmap{1}}{Top-down scene}
   \hbstep{2}{Plan route}{\hbmap{2}}{Path + robot position}}
  {\hbstep[274]{3}{Follow path}{\hbmotion}{Velocity commands}}
  {\includegraphics[width=79pt,height=35pt,keepaspectratio]{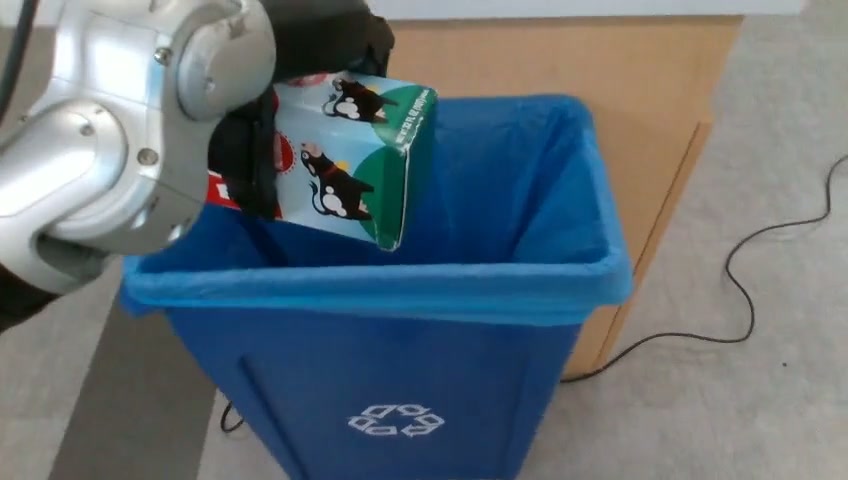}}
\caption{Physical skills on the G1. We implement five skills as code-based policies spanning locomotion and manipulation.}
\label{fig:app-skills}
  \endgroup
\end{figure*}

Each skill is a code-based policy that combines perception and motion
control to translate parameters specified by the VLM into physical
actions.
The VLM specifies targets through map or egocentric point-and-click
interfaces and sequences skills for each task. Below, we describe the
core skills and their reported outcomes (Fig.~\ref{fig:app-skills}), then
explain how developers can reconfigure and extend the library for new tasks.

\par\medskip\noindent\textbf{Pick.}
The VLM selects a hand and a point on the object in the camera image.
On hardware, SAM~2.1~\citep{ravi2024sam2} segments the selected
object and SAMURAI~\citep{yang2024samurai} tracks it. The skill
projects the masked depth from Fast-FoundationStereo~\citep{wen2026fastfoundationstereo}
into 3D to estimate a grasp pose. The arm planner fits a spline through the approach,
grasp, and lift poses, solves inverse kinematics along the path, and
checks for collisions. If the hand closes without contact,
the skill can try another grasp or adjust the robot's stance and replan.
After a bounded number of retries, it returns the reason for failure
to the VLM.

\par\medskip\noindent\textbf{Place.}
The place skill constructs a local top-down view from the current RGB-D
point cloud. The VLM specifies the hand holding the object and selects a
release point in this view. The skill combines this point with the release
height to determine the 3D placement position relative to the robot's torso.
The arm planner uses inverse kinematics to check reachability. If reachable,
the skill moves the object to the release position, opens the hand, and
retracts the arm. Otherwise, it keeps the hand closed and reports the failure
so the VLM can choose a closer position and retry.

\par\medskip\noindent\textbf{Open drawer.}
The VLM selects a hand and a target drawer in the camera image.
The skill segments the drawer and projects its masked depth into a
3D point cloud, from which it estimates the handle position.
The robot hooks its fingers under the handle and steps backward
to pull the drawer open. The skill reports the outcome to the VLM.

\par\medskip\noindent\textbf{Pick from drawer.}
Once the drawer is open, the VLM selects a hand and clicks the object.
The skill segments the object and uses depth to locate it. It moves
the hand above the object, descends for a top-down grasp, and lifts
the object out of the drawer. Local retries allow another grasp
attempt before the skill reports the outcome to the VLM.

\par\medskip\noindent\textbf{Navigate.}
The VLM selects a destination and a point to face on arrival.
\method plans a path to the destination using an occupancy grid
derived from the reconstructed scene.
To follow the waypoints, \method uses the robot's current position and
heading, localized in the reconstructed map, to update forward, lateral, and
angular velocity commands. The pretrained AMO
controller~\citep{li2025amo} executes these commands while maintaining balance.

\par\medskip\noindent\textbf{Adding skills and controllers.}
To add a skill or controller, developers implement a module specifying
its inputs, planning and execution routines, required robot commands,
and possible failures. A single registry entry then lets the VLM
combine the new skill with existing ones in the same plan
(Appendix~\ref{app:extending}).

\section{Experiments}

\begin{figure}[!t]
  \centering
  \begingroup
\newcommand{\hbscene}[2]{\begin{tikzpicture}[inner sep=0pt,outer sep=0pt]
    \node (scene) {#1};
    \node[anchor=north west,rounded corners=1.6pt,fill=white,fill opacity=.95,
          text opacity=1,text=black!90,font=\sffamily\scriptsize,
          inner xsep=4pt,inner ysep=1.5pt,minimum height=11pt]
      at ([xshift=3pt,yshift=-3pt]scene.north west) {#2};
  \end{tikzpicture}}
\newcommand{\hbscenepair}[4]{\hbox to \linewidth{\hbscene{#1}{#2}\hfil\hbscene{#3}{#4}}}
\vbox{\offinterlineskip
  \hbscenepair{\includegraphics[width=.492\linewidth]{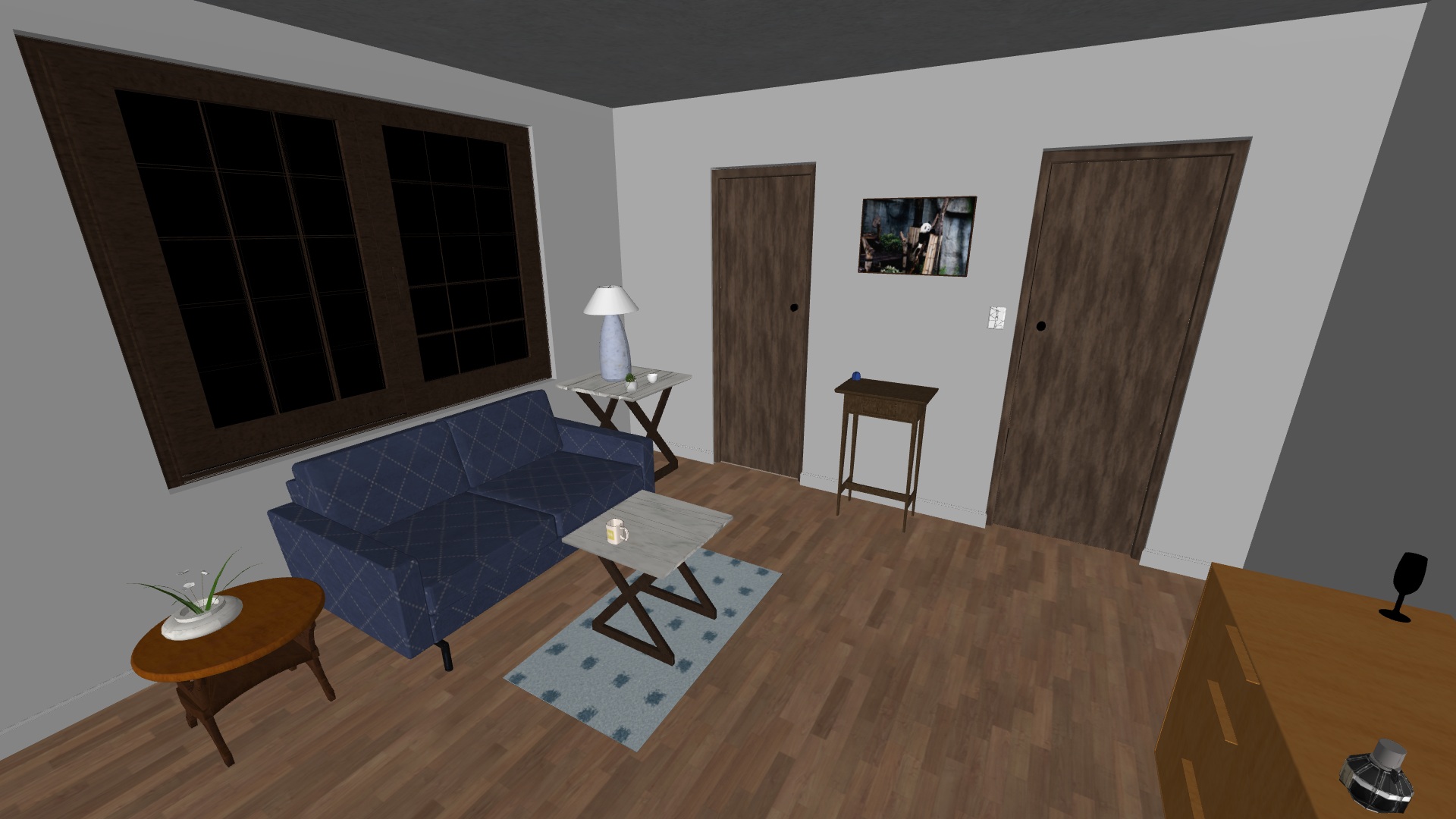}}{Tidy the living room}
    {\includegraphics[width=.492\linewidth]{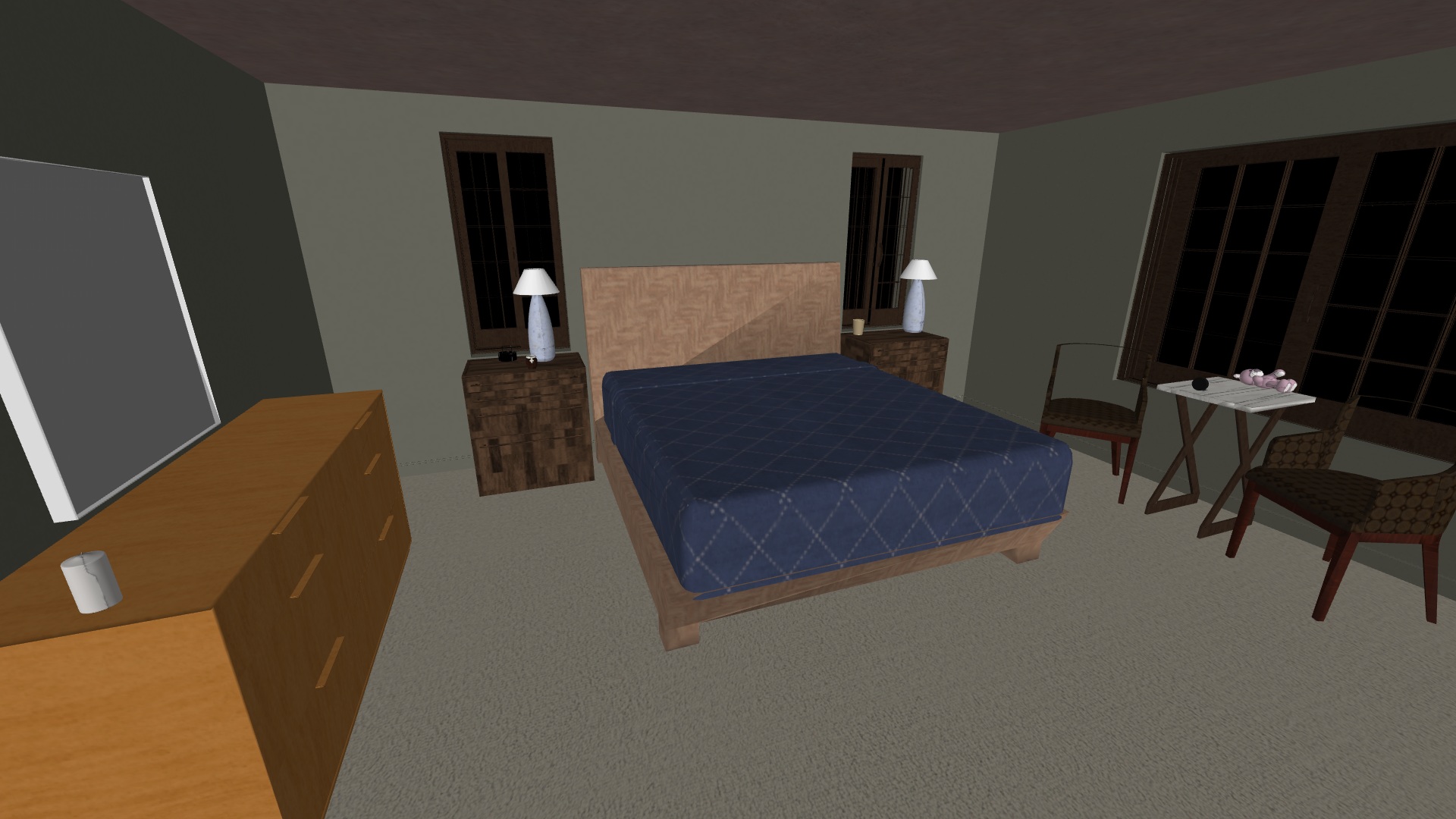}}{Prepare the guest room}
  \vskip .016\linewidth
  \hbscenepair{\includegraphics[width=.492\linewidth]{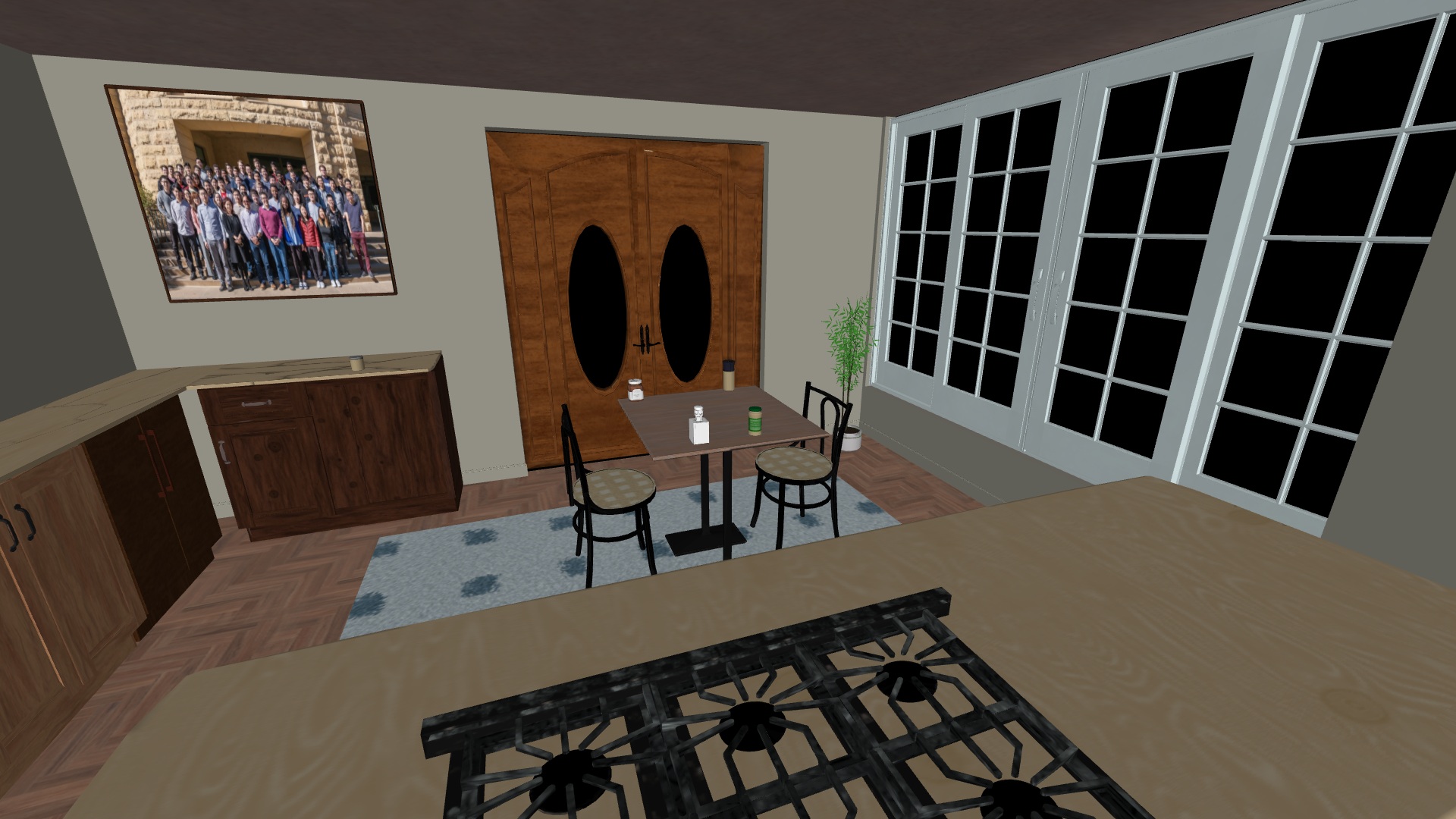}}{Clear the breakfast table}
    {\includegraphics[width=.492\linewidth]{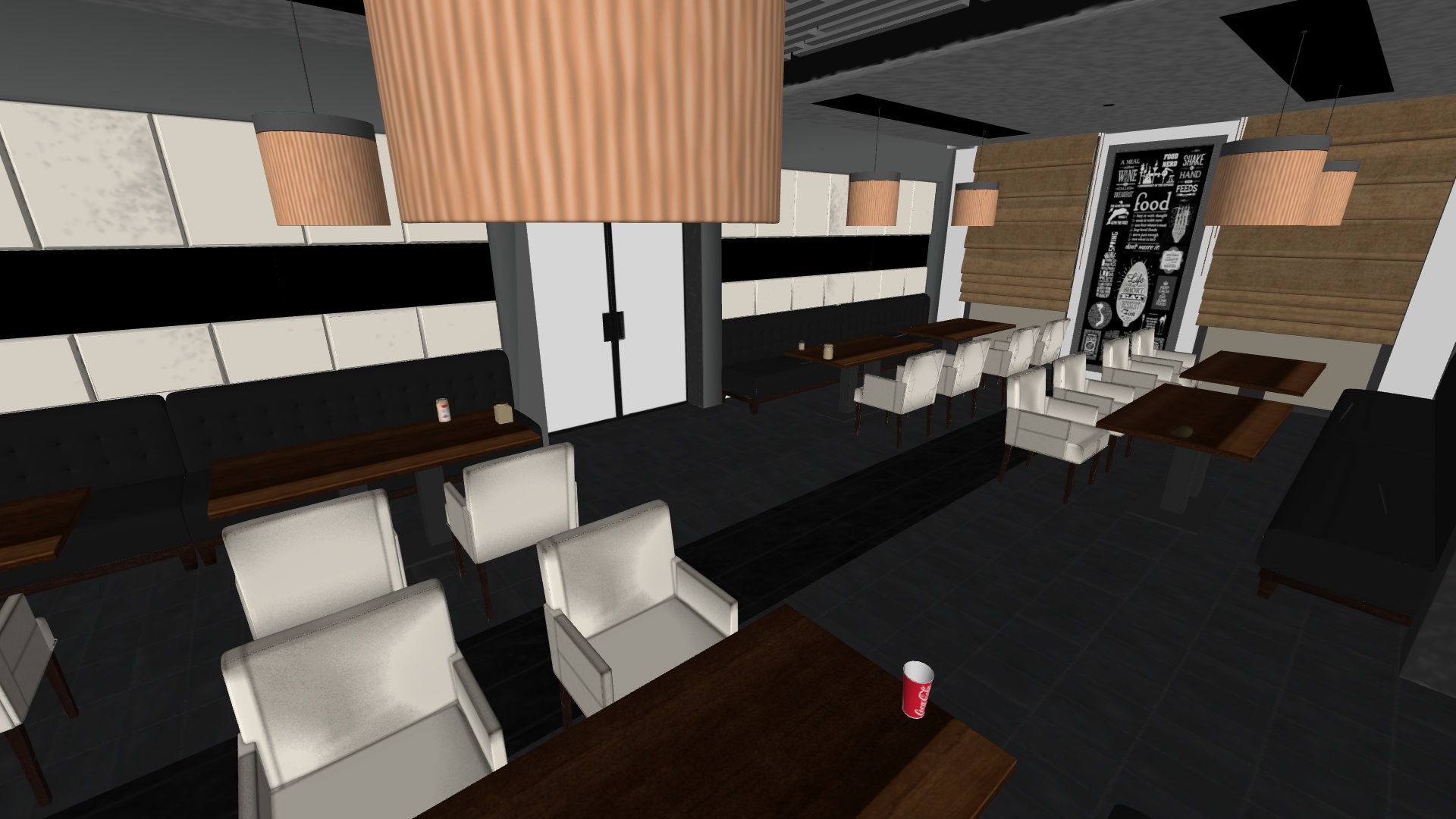}}{Set up for Sunday brunch}
  \vskip .016\linewidth
  \hbscenepair{\includegraphics[width=.492\linewidth]{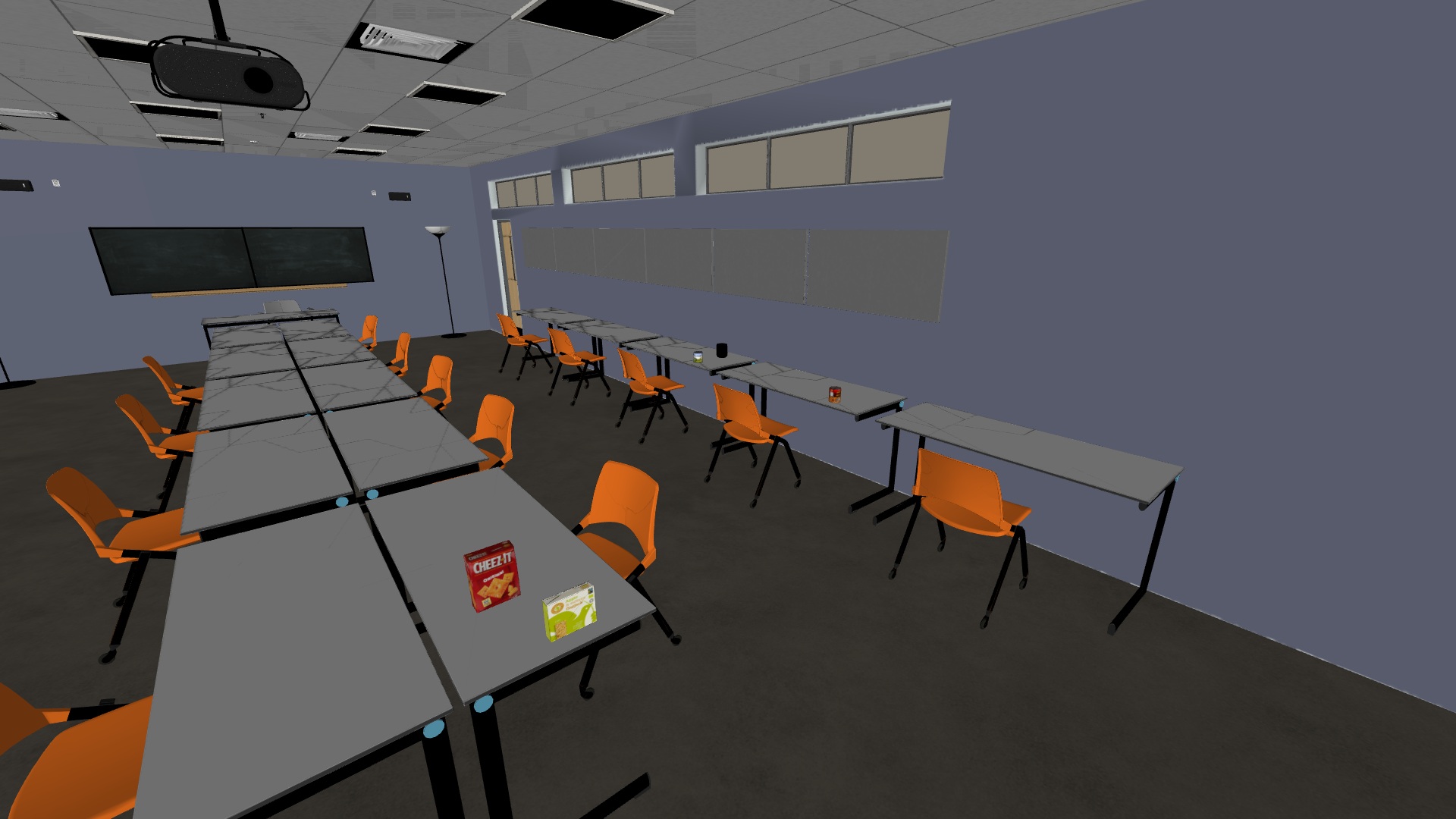}}{Distribute food samples}
    {\includegraphics[width=.492\linewidth]{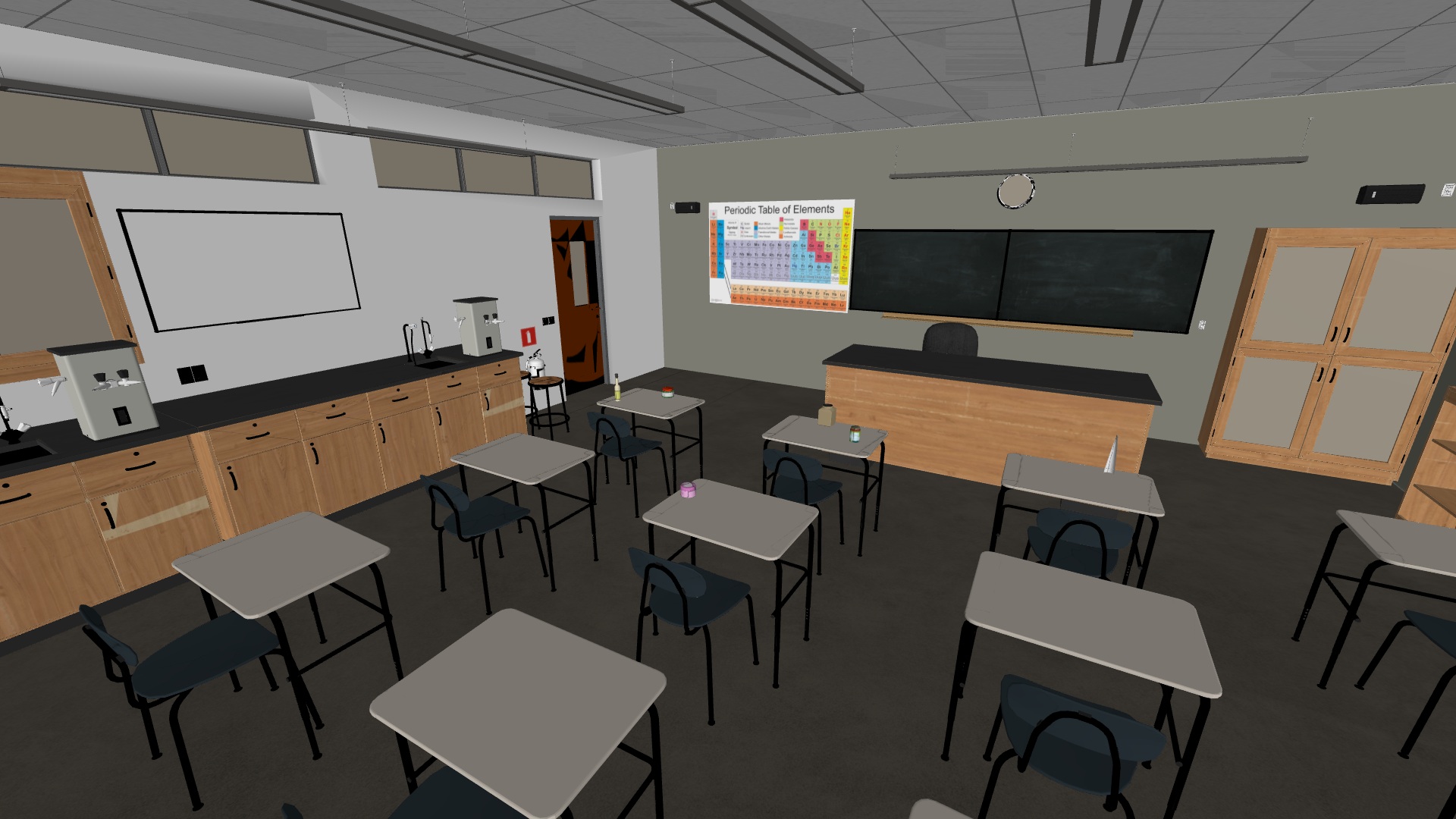}}{Prepare the chemistry lab}
  \vskip .016\linewidth
  \hbscenepair{\includegraphics[width=.492\linewidth]{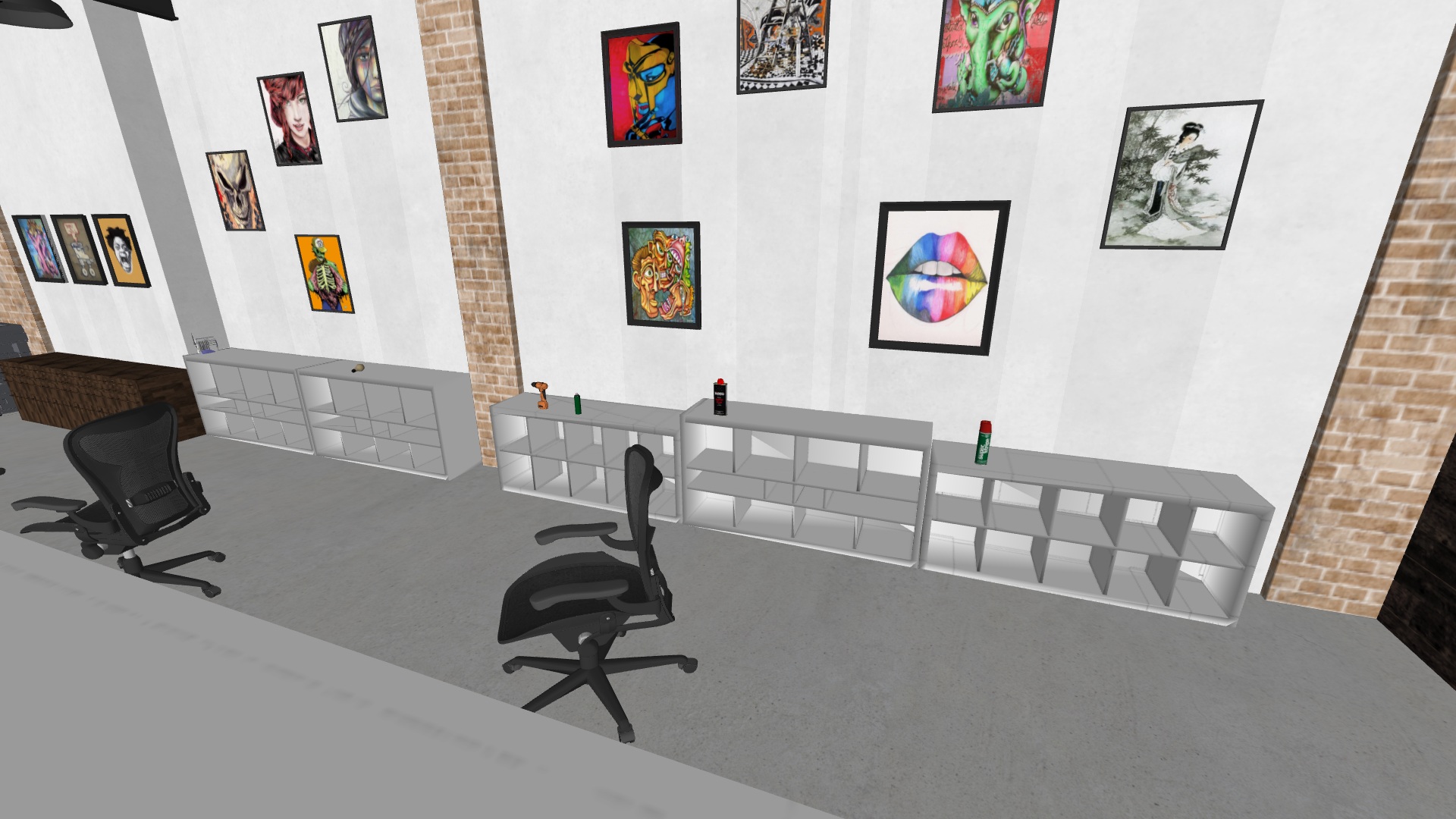}}{Sort maintenance items}
    {\includegraphics[width=.492\linewidth]{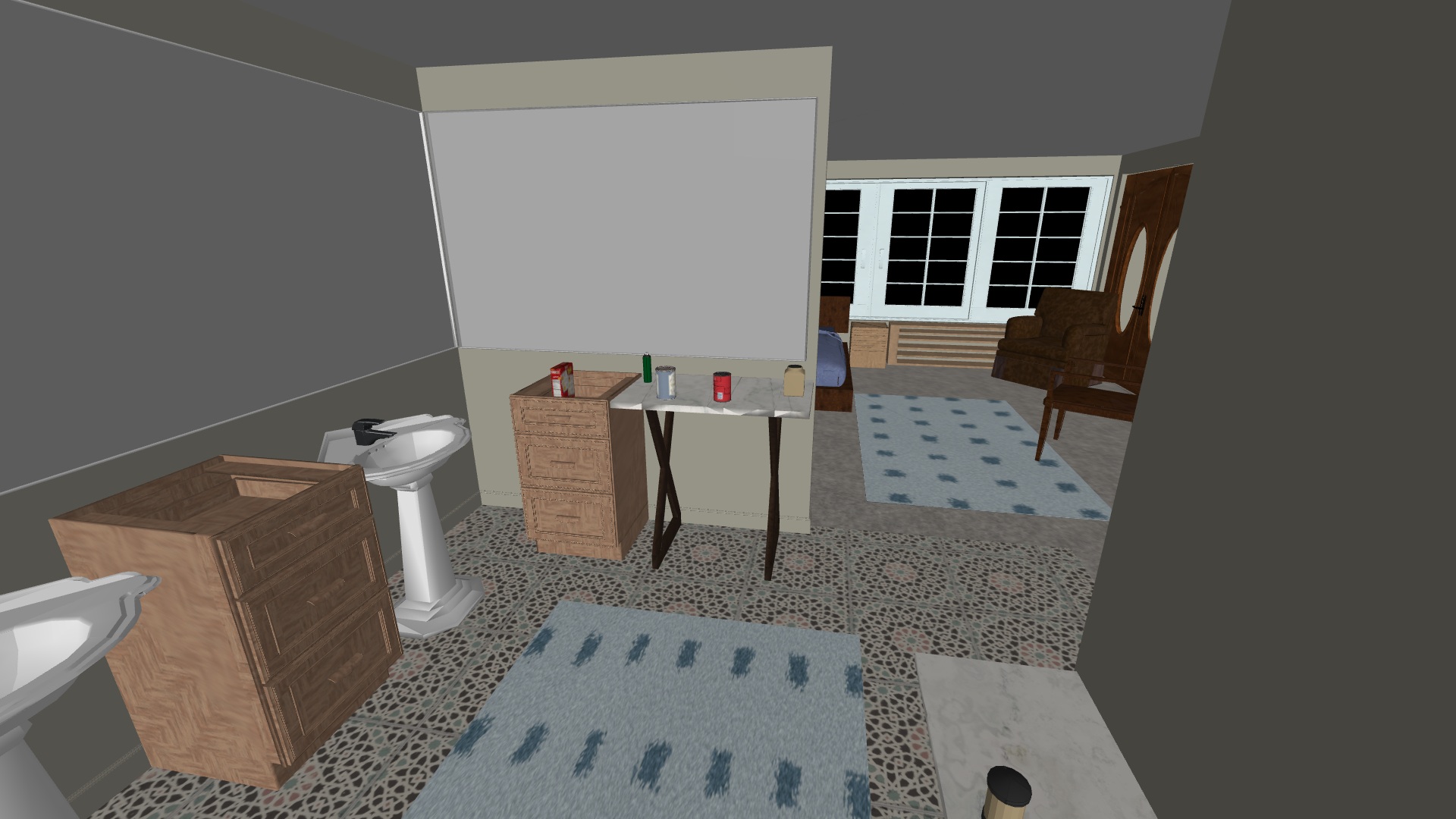}}{Clear the tiler's workspace}}
\caption{Eight tasks in distinct BEHAVIOR-1K scenes. Tasks range from placing a candle by a bed in a guest room to returning a cordless drill to a shelf in a shared office. Tables~\ref{tab:behavior-tasks-1} and~\ref{tab:behavior-tasks-2} list all 25 tasks and their objects.}
\label{fig:app-task-diversity}
  \endgroup
\end{figure}

We study how scene context, skill composition, and model choice
support \method's multi-step task execution across varied
environments without additional policy training.
We ask how well \method can reuse the same skills as objects,
goals, and room layouts change.
To this end, we construct 25 multi-object tasks in 20 distinct
BEHAVIOR-1K scenes~\citep{li2023behavior}
(Fig.~\ref{fig:app-task-diversity} and Appendix~\ref{app:behavior-tasks}).
Tasks range from tidying a living room to distributing food samples
in a classroom and sorting maintenance items in a shared office.

These underspecified, room-scale tasks require semantic understanding
of the environment, task decomposition, navigation beyond the current
egocentric view, and coordination of multiple physical actions.
For example, the hotel brunch task asks the robot to place a
soda cup ``where guests get their cold drinks.'' The robot must
infer which table serves drinks, then navigate across the dining
room to pick up the cup and two jars and deliver each to a
different table.

We use these scenes for the map, scene memory, and VLM ablations.
We simulate the G1 in MuJoCo~\citep{todorov2012mujoco}
and initialize the map and scene memory from the simulator
to evaluate task execution independently of exploration. We cap
each episode at 75 VLM decisions to limit API costs and prevent
impractically long run times.

At the end of each episode, we check which objects are at their
intended destinations. We report \emph{success rate} as the fraction
of the 25 tasks with all three objects correctly placed. To capture
partial completion, we also report \emph{progress rate} as the
fraction of the 75 requested placements that are correct.

\subsection{How Do the Map and Scene Memory Contribute to \method's Performance?}
We measure how the map and scene memory affect task success and
tool use by removing each separately and then both together.
In all four settings, Opus~5.5 orchestrates the skills and sees
past egocentric views, recent skill calls, and their outcomes.

With the map, the VLM observes the robot's pose and selects
navigation goals in the map frame. Scene memory links objects
and landmarks to their locations on the map. Without the map,
the VLM navigates using robot-relative commands, and scene memory
describes where objects are relative to one another or to nearby
landmarks. Without scene
memory, the VLM receives no initial semantic context about objects,
landmarks, or their locations.

We find that combining the map and scene memory allows \method
to achieve a higher task success rate with fewer tool calls
(Fig.~\ref{fig:map-memory}). With both inputs, \method completes
76\% of tasks, compared with at most 12\% when either the map or
scene memory is missing. On 15 of the 25 tasks, \method succeeds
only with both. The full system averages 16.7 tool calls per run,
at least 40\% fewer than with the map alone, scene memory alone,
or neither.

We attribute these gains to the complementary roles of the two inputs.
Scene memory helps the VLM infer where objects belong, while the map
helps it plan how to reach them and their destinations.
These findings motivate autonomous exploration before deployment,
which lets \method build the map and scene memory from the robot's
own observations.

\par\smallskip
\noindent\begin{minipage}{\columnwidth}
  \centering
  \includegraphics[width=\columnwidth]{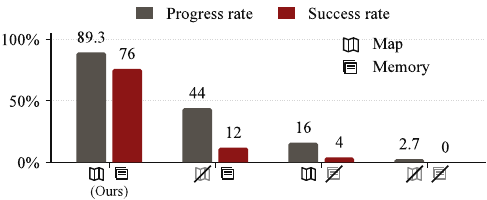}
  \par\vspace{-4pt}
  \setlength{\abovecaptionskip}{2pt}
  \captionof{figure}{Map and memory improve task completion (run with Opus 5.5).}
  \label{fig:map-memory}
  \vspace{-4pt}
\end{minipage}\par\smallskip

\subsection{How Do Model Choice and Reasoning Effort Affect Performance, Cost, and Response Time?}
We study the trade-offs between task performance, inference cost,
and response time across 12 VLMs from the GPT, Claude, and Qwen
families. We evaluate each model on the same 25 tasks using
\method with both the map and scene memory. We report mean tool
calls and estimated API cost per episode, along with mean response
time per valid decision.

Our comparison shows how much progress \method can make within
a given inference budget. On the cost--progress frontier,
Astra reaches 92\% progress at \$3.95 per run with xhigh reasoning
effort (Fig.~\ref{fig:model-pareto}), while Luna, Terra, and Sonnet
offer lower-cost alternatives under \$2.50 per run. At high reasoning
effort, Astra, Fable, and Opus tie at 72\% task success. Among the
three, Astra achieves the highest progress, the lowest cost per run,
and the shortest mean response time (Table~\ref{tab:model-results}).

\par\smallskip
\noindent\begin{minipage}{\columnwidth}
  \captionof{table}{Model and reasoning-effort comparison.}
  \label{tab:model-results}
    \centering\small
  \setlength{\tabcolsep}{2pt}
  \renewcommand{\arraystretch}{1.12}
\begin{tabular*}{\linewidth}{@{\extracolsep{\fill}}lrrrrr@{}}
\toprule
Model & \shortstack{Success\\rate} & \shortstack{Progress\\rate} & \shortstack{Est. cost\\(\$/run)} & \shortstack{Tool\\calls} & \shortstack{Response\\time (s)} \\
\midrule
GPT-6 Astra & & & & & \\
\quad Xhigh & \textbf{84\%} & \textbf{92.0\%} & 3.95 & 14.36 & 35.0 \\
\quad High & 72\% & 89.3\% & 3.75 & 14.48 & 12.6 \\
\quad Medium & 48\% & 77.3\% & 3.52 & 14.08 & 14.7 \\
GPT-5.6 Sol & 32\% & 73.3\% & 1.95 & 17.92 & 17.4 \\
GPT-5.6 Terra & 48\% & 74.7\% & 1.15 & 20.56 & 20.7 \\
GPT-5.6 Luna & 32\% & 62.7\% & 0.18 & 30.76 & 28.8 \\
\addlinespace[3pt]
Claude Fable 5.2 & & & & & \\
\quad Max & \underline{80\%} & \underline{90.7\%} & 29.23 & \textbf{13.84} & 353.1 \\
\quad High & 72\% & 86.7\% & 8.71 & 15.04 & 27.9 \\
\quad Medium & 68\% & 88.0\% & 6.29 & \underline{13.92} & \textbf{10.2} \\
Claude Opus 5.5 & 72\% & 86.7\% & 4.55 & 16.36 & 16.2 \\
Claude Sonnet 5.5 & 56\% & 78.7\% & 2.44 & 19.00 & \underline{10.8} \\
Claude Haiku 4.5 & 0\% & 10.7\% & 3.89 & 60.00 & 23.2 \\
\addlinespace[3pt]
Qwen3.5 397B & 40\% & 66.7\% & 1.46 & 39.24 & 90.5 \\
Qwen3.5 122B & 16\% & 56.0\% & 0.93 & 37.84 & 266.8 \\
Qwen3.5 9B & 20\% & 42.7\% & \underline{0.15} & 49.76 & 123.5 \\
Qwen3.5 4B & 4\% & 26.7\% & \textbf{0.05} & 27.12 & 117.6 \\
\bottomrule
\end{tabular*}
  \par\vspace{2pt}{\footnotesize Bold and underlined values mark the best
  and second-best results.}
\end{minipage}\par\smallskip

\par\smallskip\vspace{3pt}
\noindent\begin{minipage}{\columnwidth}
  \centering
  \includegraphics[width=\columnwidth]{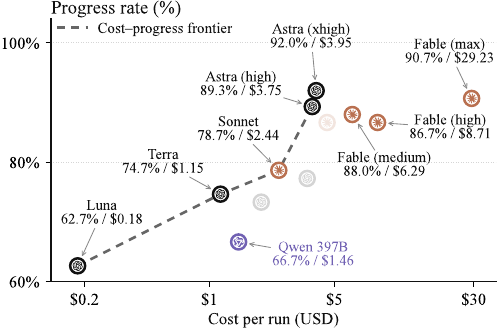}
  \par\vspace{-2pt}
  \setlength{\abovecaptionskip}{2pt}
  \captionof{figure}{Cost and progress for configurations reaching at least
  60\% progress. We use high reasoning effort where available unless specified.}
  \label{fig:model-pareto}
\end{minipage}\par\smallskip

To study how orchestration performance scales with model size,
we compare four Qwen3.5 models~\citep{qwen3.5} by total parameter
count. We find that larger models consistently place more objects
correctly, with progress rising from 26.7\% at 4B to 66.7\% at 397B.
Task success also rises overall, from 4\% to 40\%, but dips slightly
between 9B and 122B.

\Needspace{5\baselineskip}
We additionally observe that higher reasoning effort improves task
completion for GPT-6 Astra and Claude Fable~5.2, although the increase
in response time at the highest setting is strongly model-dependent
(Table~\ref{tab:model-results}). Raising effort from medium to high
improves success by 24 percentage points for Astra and 4 for Fable.
At the highest settings, we allow more time per decision. Moving
from high to xhigh raises Astra's success rate from 72\% to 84\%
with roughly $3\times$ the mean response time. Moving from high to
max raises Fable's success rate from 72\% to 80\% with roughly
$13\times$ the mean response time.

\subsection{How Does \method Generalize Compared with a VLA?}
We compare \method with $\Psi_0$, a humanoid vision-language-action
(VLA) model~\citep{wei2026psi0}, on single-object and multi-object tasks
in the simulated kitchen where $\Psi_0$ was trained.
We evaluate \method without fine-tuning in both settings.
The single-object task, LocoPick in
\href{https://github.com/physical-superintelligence-lab/SIMPLE}{SIMPLE}~\citep{simple2026readme,wei2026simple},
is in-distribution (ID) for $\Psi_0$. It requires the G1 to move
a cracker box into a basket on another table. We evaluate \method
on the 30 benchmark starting states.

For the multi-object comparison, we introduce new objects and ten
new tasks in $\Psi_0$'s training kitchen. These tasks are out of
distribution (OOD) for $\Psi_0$ and each requires three deliveries
in one episode.
A high-level VLM planner assigns $\Psi_0$
one subtask at a time. A \textit{System~1.5} monitor tracks the robot's
progress in simulation and reports whether $\Psi_0$ completed the
subtask. The planner then moves on or revises its instruction.

We evaluate both systems from the same three starting states per new
task, with identical scoring.
Progress measures completed deliveries out of~90. Success measures
fully completed episodes out of~30.

On multi-step tasks with new objects, \method achieves a success
rate of 36.7\% (11 of 30 episodes), compared with 0\% for
VLM-assisted $\Psi_0$ (Table~\ref{tab:psi0}). Across all 30 episodes,
$\Psi_0$ makes just one delivery, the original cracker box.
\method completes seven of the ten tasks at least once.

Both systems use a VLM for task planning. In the baseline, the VLM
passes each subtask to $\Psi_0$'s learned policy as a language
instruction. In \method, the VLM uses visual reasoning to select
reusable skills and specify their targets. These skills translate
the targets into robot actions without requiring additional
task-specific demonstrations.
Our results suggest that this approach helps \method generalize to
new objects and multi-step tasks.
Some tables in this kitchen fall below the skills' intended height
range, which may partly explain why \method succeeds less often
here than on our multi-object tasks in BEHAVIOR-1K scenes.

\par\medskip
\noindent\begin{minipage}{\columnwidth}
  \captionof{table}{VLA comparison over 30 episodes per setting.}
  \label{tab:psi0}
  \centering\small
  \setlength{\tabcolsep}{2pt}
\begin{tabular*}{\linewidth}{@{\extracolsep{\fill}}lccc@{}}
\toprule
 & \shortstack{Single Object\\(ID for $\Psi_0$)} & \multicolumn{2}{c@{}}{\shortstack{Multi-Object\\(OOD for $\Psi_0$)}} \\
\cmidrule(lr){2-2}\cmidrule(l){3-4}
System & Success $=$ progress & Success rate & Progress rate \\
\midrule
HomeBody & \textbf{70.0\%} & \textbf{36.7\%} & \textbf{76.7\%} \\
$\Psi_0$ & 60.0\% & 0.0\% & 1.1\% \\
\bottomrule
\end{tabular*}
\end{minipage}\par\smallskip

\Needspace{6\baselineskip}
\subsection{How Reliable Are the Individual Skills?}
We evaluate picking, placing, and navigation independently in
simulation and on the physical G1 (Table~\ref{tab:skill-success}).

For picking and placing, we run 39 trials per skill in simulation
(13 objects, three trials each) and 21 per skill on hardware
(Fig.~\ref{fig:app-pick-place-objects} and Appendix~\ref{app:pick-place-objects}).
We vary the object and its position on the table for picking.
A pick succeeds if the robot lifts the object clear of the table
and holds it for five seconds. To evaluate placing independently,
we start with the object in hand and vary the position of a target
plate. The released object must come to rest on the plate with
its center inside the rim.

We find that both manipulation skills are robust across the tested
objects and target positions within their intended operating range.
Picking and placing succeed in 92.3\% and 97.4\% of simulation trials,
respectively. On hardware, both succeed in 85.7\% of trials.
We suspect that segmentation errors and differences
in contact dynamics contribute to the slight decrease on hardware.
When individual attempts fail, \method supports recovery through
local skill retries and VLM replanning.

We evaluate navigation across 20 goals in a real kitchen and its
digital twin. We measure position and absolute heading errors
relative to the requested pose. Ground-truth poses come from motion
capture in the real kitchen and the simulator in its digital twin.
Median position error is lower on hardware (12.1 vs.\ 17.3\,cm
in simulation), while median heading error is slightly higher
($3.68^{\circ}$ vs.\ $2.85^{\circ}$).
This level of navigation accuracy helps bring targets within
the robot's reachable workspace for manipulation-based skills.
The VLM can additionally retry navigation to adjust the robot's
position if needed.

\par\smallskip
\noindent\begin{minipage}{\columnwidth}
  \captionof{table}{Skill performance in simulation and the real world.}
  \label{tab:skill-success}
  \centering\small
\setlength{\tabcolsep}{3pt}
\begin{tabular*}{\linewidth}{@{\extracolsep{\fill}}llrr@{}}
\toprule
Skill & Metric & Simulation & Real world \\
\midrule
Pick & Success rate & 36/39 (92.3\%) & 18/21  (85.7\%) \\
Place & Success rate & 38/39 (97.4\%) & 18/21 (85.7\%) \\
\midrule
Navigation & Position error & 17.3 cm & 12.1 cm \\
 & Heading error & $2.85^{\circ}$ & $3.68^{\circ}$ \\
\bottomrule
\end{tabular*}
\end{minipage}\par\smallskip

\Needspace{6\baselineskip}
\subsection{Which Sensing Modalities Improve Reconstruction?}
We study which combination of sensing modalities during exploration
yields the most accurate reconstruction. In the same kitchen, we
compare wide- and narrow-FOV video, each with and without SLAM.

We align a held-out LiDAR scan from a separate traversal to the
exploration map using the floor and room perimeter. To avoid
overrepresenting any one surface type, we evaluate
two worktops, two cabinet fronts, and a wall. For each
region, we compute the mean distance from LiDAR points to the
nearest reconstructed surface. We average the five regional errors
so that each region contributes equally, regardless of scan density.

We find that combining SLAM with wide-FOV video yields
the lowest mean reconstruction error. The error more than quadruples
when we omit SLAM or switch to the narrow-FOV camera
(Table~\ref{tab:reconstruction}).

\Needspace{4\baselineskip}
Fig.~\ref{fig:reconstruction-inputs} shows why \method combines SLAM
with wide-FOV video. Without SLAM, the reconstruction still captures
objects on the worktops but distorts the room's geometry. The resulting
map can misrepresent the space available for navigation.
When we remove the wide-FOV camera but retain SLAM, the reconstruction
misses much of the worktop, along with the bottle and countertop oven.
This leaves the VLM with less information about where to find and
place objects. Without either input, the reconstruction fails to
recover both the room layout and the worktop details.

\par\smallskip
\noindent\begin{minipage}{\columnwidth}
  \captionof{table}{Reconstruction error against the held-out LiDAR map (cm).}
  \label{tab:reconstruction}
  \centering\small
\definecolor{hbFull}{HTML}{8C1515}
\definecolor{hbOther}{HTML}{67615A}
\newcommand{\hbDistance}[2]{\begin{tikzpicture}[x=38pt,y=1pt,baseline=-.5pt]
    \fill[black!7] (0,0) rectangle (1,5);
    \fill[#1] (0,0) rectangle ({#2/90},5);
  \end{tikzpicture}\hspace{4pt}\makebox[17pt][r]{#2}}
\setlength{\tabcolsep}{1pt}
\renewcommand{\arraystretch}{1.06}
\begin{tabular*}{\linewidth}{@{\extracolsep{\fill}}lcr@{}}
\toprule
Configuration & Mean error $\downarrow$ & $\Delta$ vs.\ HomeBody\\
\midrule
\textbf{HomeBody (Ours)} & \textbf{\hbDistance{hbFull}{6.5}} & ---\\
w/o SLAM & \hbDistance{hbOther}{28.0} & $+21.5$\\
w/o wide-FOV camera & \hbDistance{hbOther}{32.2} & $+25.8$\\
w/o both & \hbDistance{hbOther}{82.2} & $+75.7$\\
\bottomrule
\end{tabular*}
\par\smallskip
  \centering
\begingroup
\newcommand{\hbPanelWidth}{.49\linewidth}
\definecolor{hbRed}{HTML}{8C1515}
\definecolor{hbGood}{HTML}{005A40}
\definecolor{hbLoss}{HTML}{A11C16}
\newcommand{\hbMarker}[1]{\tikz[baseline=-.31em,x=1em,y=1em,line width=.105em]{\draw (-.36,.39)--(-.55,.39)--(-.55,-.39)--(-.36,-.39);
    \draw (.36,.39)--(.55,.39)--(.55,-.39)--(.36,-.39);
    \draw[line width=.135em] (-.29,0)--(.29,0);
    \ifnum#1=1 \draw[line width=.135em] (0,-.29)--(0,.29);\fi
  }\hspace{.31em}}
\newcommand{\hbPlus}[1]{\textcolor{hbGood}{\hbMarker{1}#1}}
\newcommand{\hbMinus}[1]{\textcolor{hbLoss}{\hbMarker{0}#1}}
\newcommand{\hbRoom}[3]{\scalebox{.9}{\begin{minipage}[t]{\hbPanelWidth}
    \centering\footnotesize
    \strut #1\par\vspace{1pt}
    {\fontsize{6.8}{9}\selectfont\bfseries\shortstack[l]{#2}\par}\vspace{2pt}
    #3\end{minipage}}}
\makebox[\linewidth][c]{\scalebox{.9}{\begin{minipage}[c]{\hbPanelWidth}
  \centering
  \includegraphics[width=\linewidth,trim={29bp 144bp 111bp 192bp},clip]{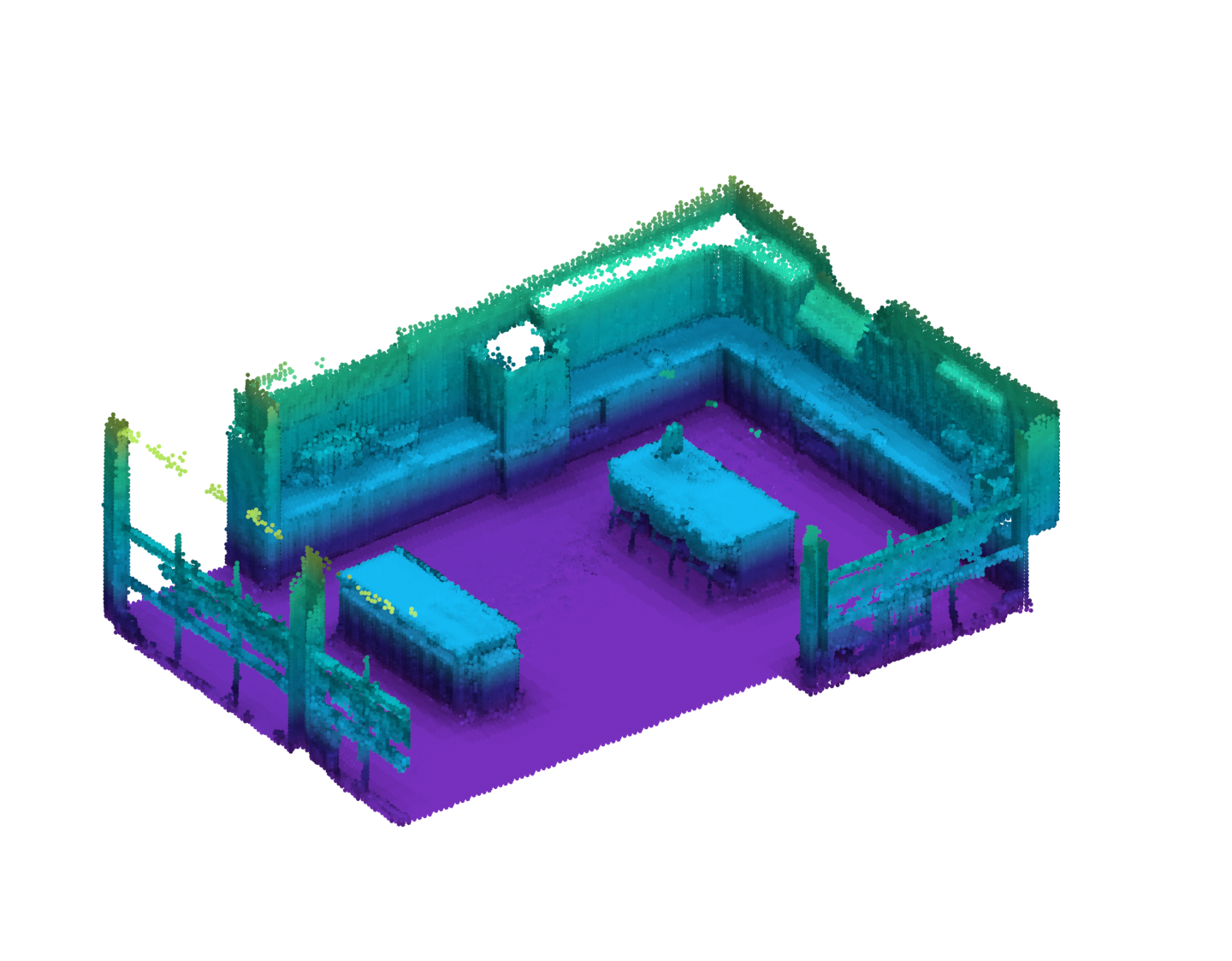}\end{minipage}}\hspace{.025\linewidth}\scalebox{.9}{\begin{minipage}[c]{.45\linewidth}
  \raggedright\footnotesize
  \textbf{LiDAR map}\\[2pt]
  Same metric scale as the four reconstructions below.
\end{minipage}}}\par\vspace{6pt}
\makebox[\linewidth][c]{\hbRoom{\textcolor{hbRed}{\textbf{HomeBody (Ours)}}}
  {\hbPlus{Preserves room geometry}\\\hbPlus{Reconstructs worktops and objects}}
  {\includegraphics[width=\linewidth,trim={20bp 88bp 120bp 108bp},clip]{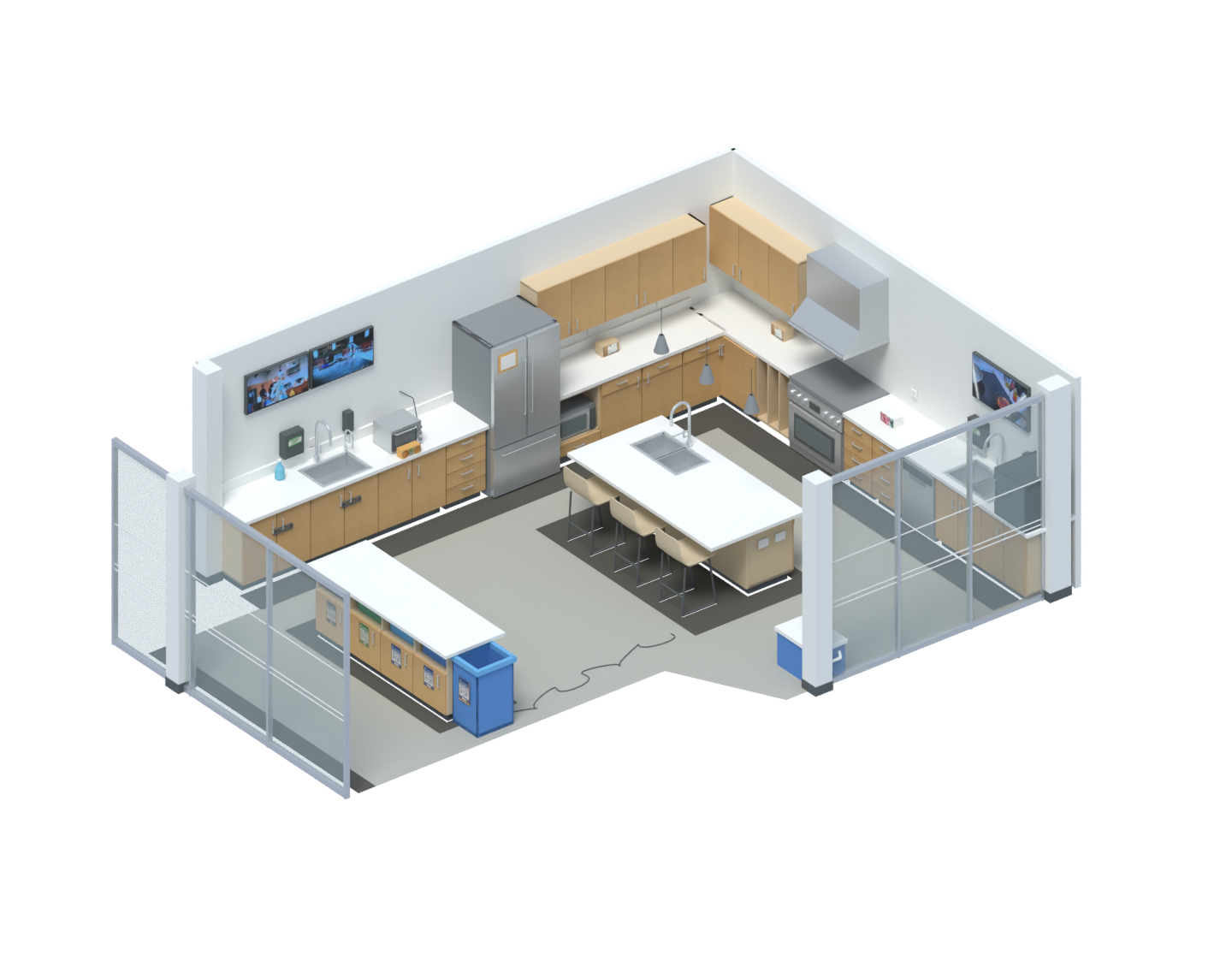}}\hspace{.06\linewidth}\hbRoom{w/o SLAM}{\hbMinus{Distorts room geometry}}
  {\includegraphics[width=\linewidth,trim={20bp 88bp 120bp 28bp},clip]{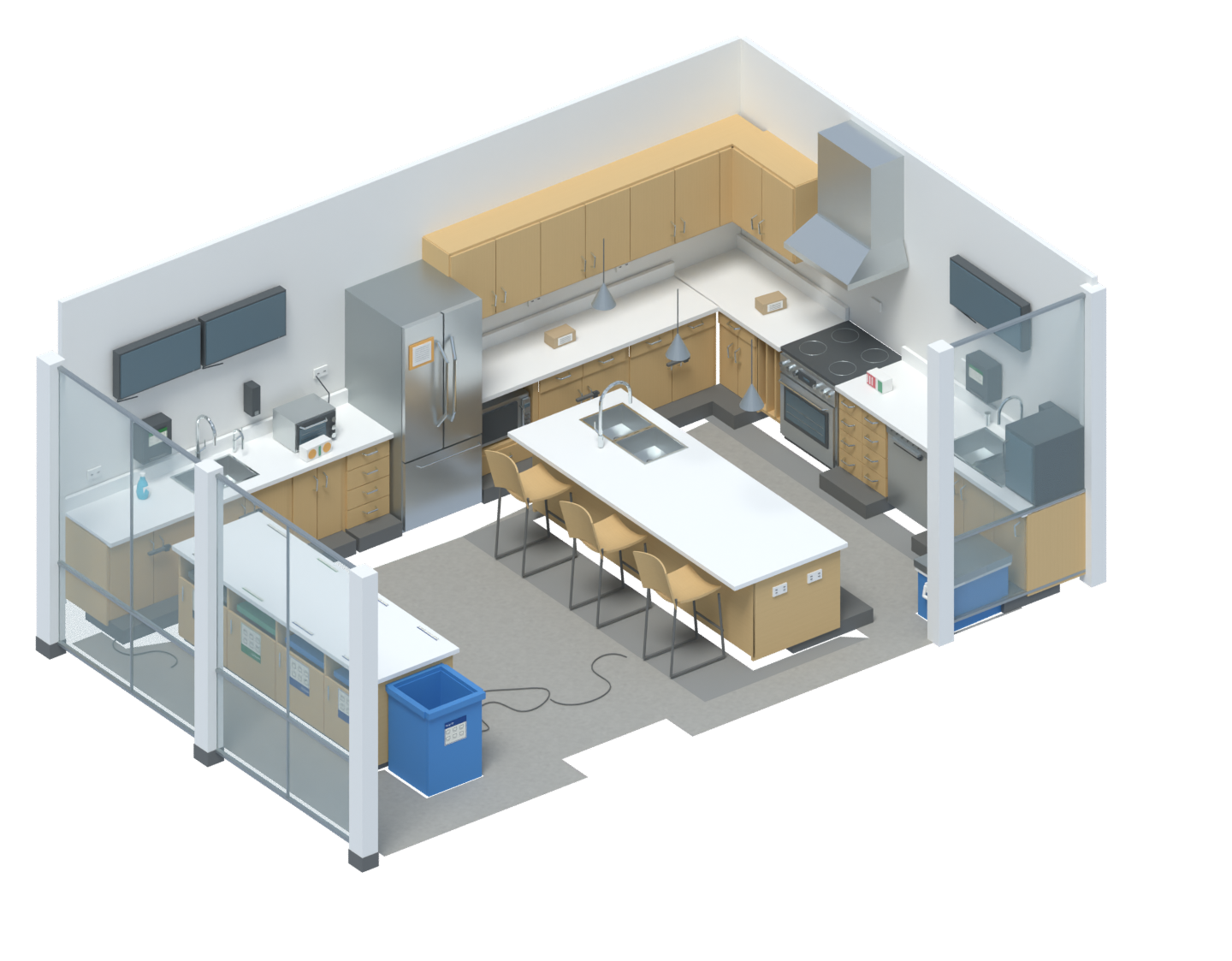}}}
\par\vspace{4.5pt}
\makebox[\linewidth][c]{\hbRoom{w/o wide-FOV camera}{\hbMinus{Fails to model worktops and objects}}
  {\includegraphics[width=\linewidth,trim={20bp 180bp 120bp 376bp},clip]{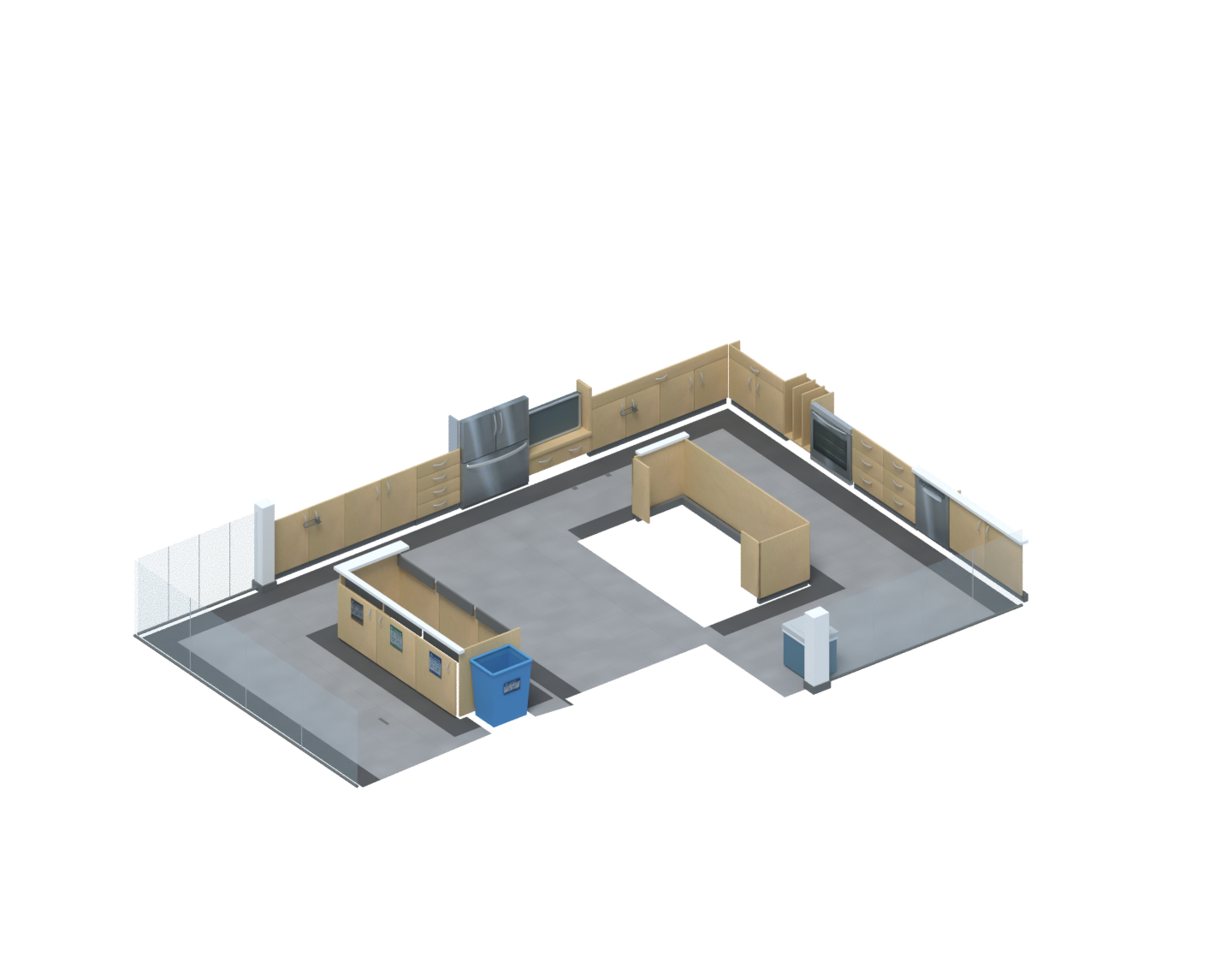}}\hspace{.06\linewidth}\hbRoom{w/o both}
  {\hbMinus{Fails to recover the room layout}\\\hbMinus{Fails to model worktops and objects}}
  {\includegraphics[width=\linewidth,trim={200bp 260bp -60bp 376bp},clip]{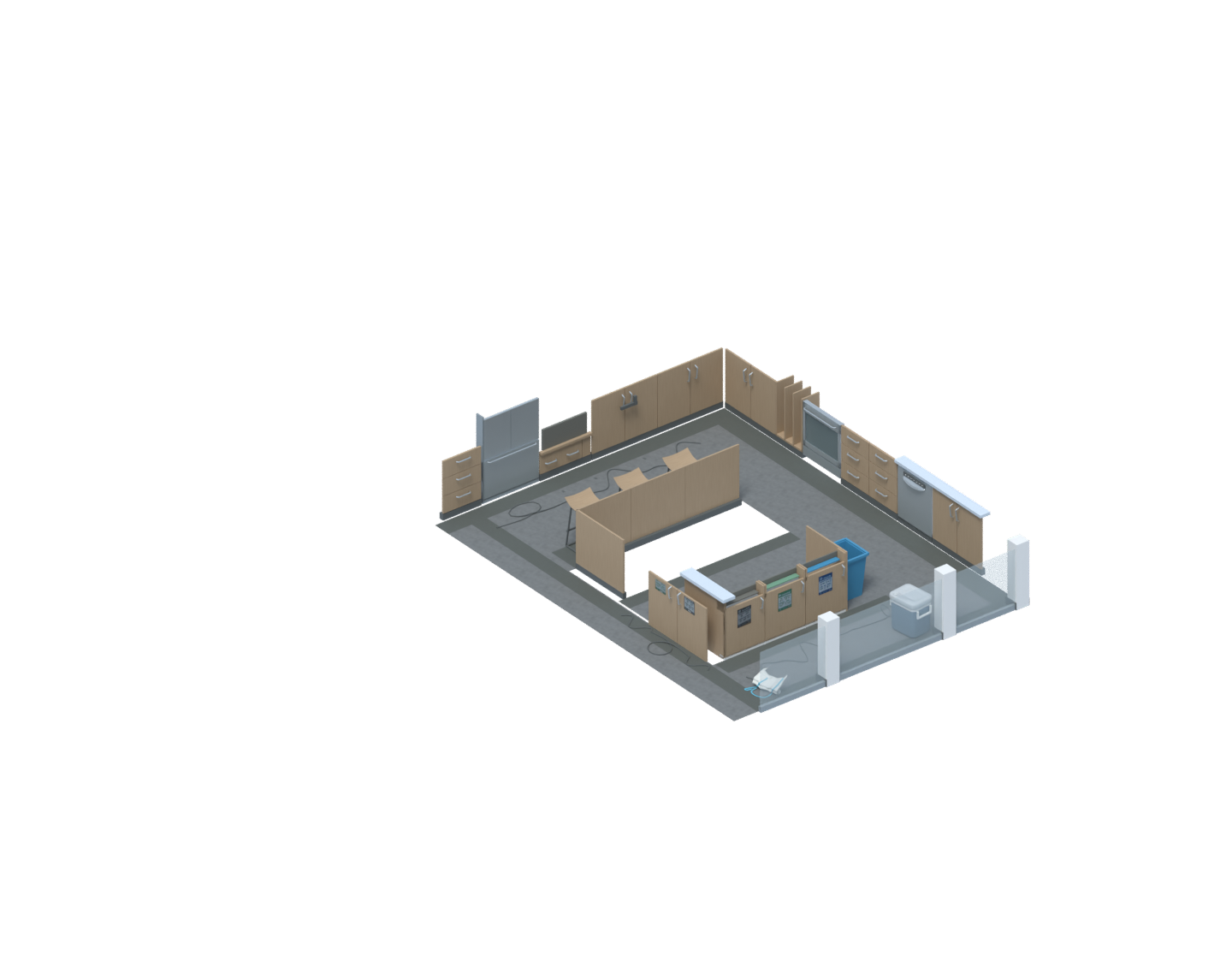}}}
\endgroup
  \captionof{figure}{\textbf{Real2Sim sensing ablation.} Reconstructions using
  wide-FOV iPhone video (top) or narrow-FOV video from the downward-facing D435i (bottom),
  with SLAM (left) or without SLAM (right), from the same viewpoint.}
  \label{fig:reconstruction-inputs}
\end{minipage}\par\smallskip

\begin{figure}[!t]
  \centering
  \includegraphics[width=\linewidth]{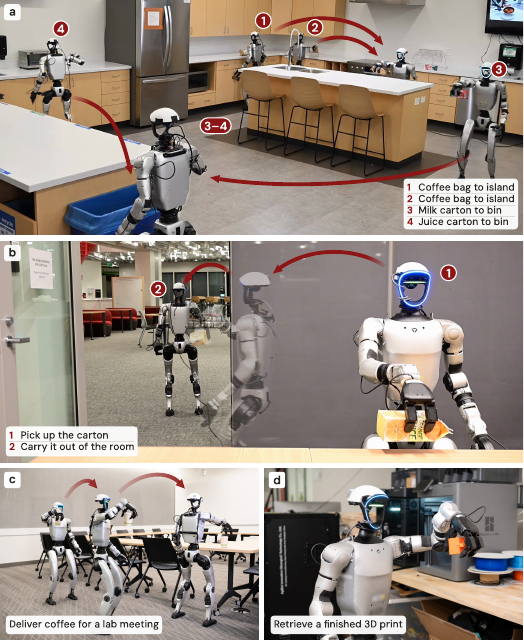}
  \par\vspace{-6pt}
  \setlength{\abovecaptionskip}{3pt}
  \caption{Continuous real-world tasks with GPT-6 Astra.}
  \label{fig:cleanup-demo}
\end{figure}

\subsection{Can \method Complete Real-World Tasks?}
We demonstrate that \method enables the G1 to explore previously
unseen real-world environments and complete multi-step tasks
autonomously. In Fig.~\ref{fig:hero},
the robot combines memory retrieval, navigation, manipulation, and
human interaction to fulfill a single request. It recalls which
drawer holds the medicine, walks to it, retrieves the bottle,
hands it to a person, and then discards a carton of spoiled milk.

The same skills let the G1 handle similar objects differently
depending on the task. In one run, the G1 tidies a kitchen through
four consecutive pick-and-place cycles, keeping some items and
discarding others, including a milk carton. In another, it carries
a carton out of the room (Fig.~\ref{fig:cleanup-demo}a--b).
It delivers coffee to a lab meeting in one environment and retrieves
a finished 3D print in another (Fig.~\ref{fig:cleanup-demo}c--d).

\Needspace{12\baselineskip}
\section{Limitations}
Reconstructing a new environment takes time and incurs API costs.
During a task, the G1 pauses between skills while the VLM reasons
about the next steps. This lets \method adapt its plan to each
skill's outcome, but the delays add up over longer tasks.
Higher reasoning effort can improve task success at the cost of
longer response times (Table~\ref{tab:model-results}).

The G1's reach and dexterity limit which objects it can handle,
and prolonged use can overheat its finger servos. A single laptop
with an RTX 4090 GPU runs our current skills and perception models,
but more demanding skills may require additional computing power.

\section{Conclusion}
\method shows that combining frontier-model reasoning,
self-collected scene context, and reusable robot skills enables
humanoids to perform multi-step tasks in unfamiliar environments
\emph{without task-specific demonstrations}.
Our studies show that spatial and semantic context improve task execution,
complementary sensing improves reconstruction, and our method generalizes
better than the VLA baseline to diverse multi-step tasks. Our VLM ablations identify
the cost--progress frontier and quantify how additional reasoning affects
task success and response time.
We open-source this recipe for others to use and extend in developing
humanoids that explore unfamiliar environments and act on open-ended requests.

\clearpage
\section*{Acknowledgments}
We thank the Stanford Institute for Human-Centered \mbox{Artificial}
Intelligence and the Wu Tsai Human Performance Alliance for
supporting this work. Gio Huh participated in the Stanford
Undergraduate Visiting Research Intern (UGVI) program with support
from Caltech as a Mark Reinecke SURF~Fellow.
We thank the Stanford Robotics Center for providing access to
the kitchen used in our experiments and Alan Yu and Sarthak Kamat
for insightful discussions.

\clearpage
\appendix
\begingroup

\subsection{Hardware and Compute for Exploration and Deployment}
\label{app:hardware}
We use an iPhone only during exploration to record wide-angle
video at $0.5\times$ for reconstruction. We open-source the design of
our \href{https://github.com/Stanford-TML/homebody/blob/main/hardware/g1_iphone_mount.stl}{3D-printable chest mount}
(Fig.~\ref{fig:app-hardware}). At deployment, the G1 relies primarily
on its onboard D435i \mbox{RGB-D} camera for perception.

In both stages, a single laptop with an NVIDIA RTX~4090 GPU
runs \method's perception models, motion planners, and robot
skills. The laptop connects to the G1 via Ethernet and queries
the remotely hosted VLM.

\begin{figure}[!ht]
  \centering
  \definecolor{mountred}{HTML}{8C1515}
  \begin{tikzpicture}[x=\linewidth,y=\linewidth,inner sep=0pt]
    \path[use as bounding box] (0,0) rectangle (1,.418);
    \begin{scope}
      \clip[rounded corners=3pt] (0,0) rectangle (.418,.418);
      \node[anchor=south west] at (0,0)
        {\includegraphics[width=.418\linewidth]{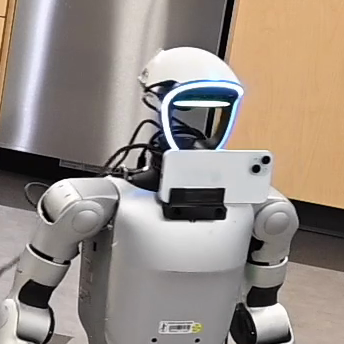}};
    \end{scope}
    \draw[mountred!90,line width=1pt]
      (.2764,.2024)--(.477,.402)
      (.2764,.1316)--(.477,.016);
    \begin{scope}
      \clip[rounded corners=3pt] (.477,0) rectangle (1,.418);
      \fill[white] (.477,0) rectangle (1,.418);
      \node at (.7385,.209)
        {\includegraphics[height=.398\linewidth]{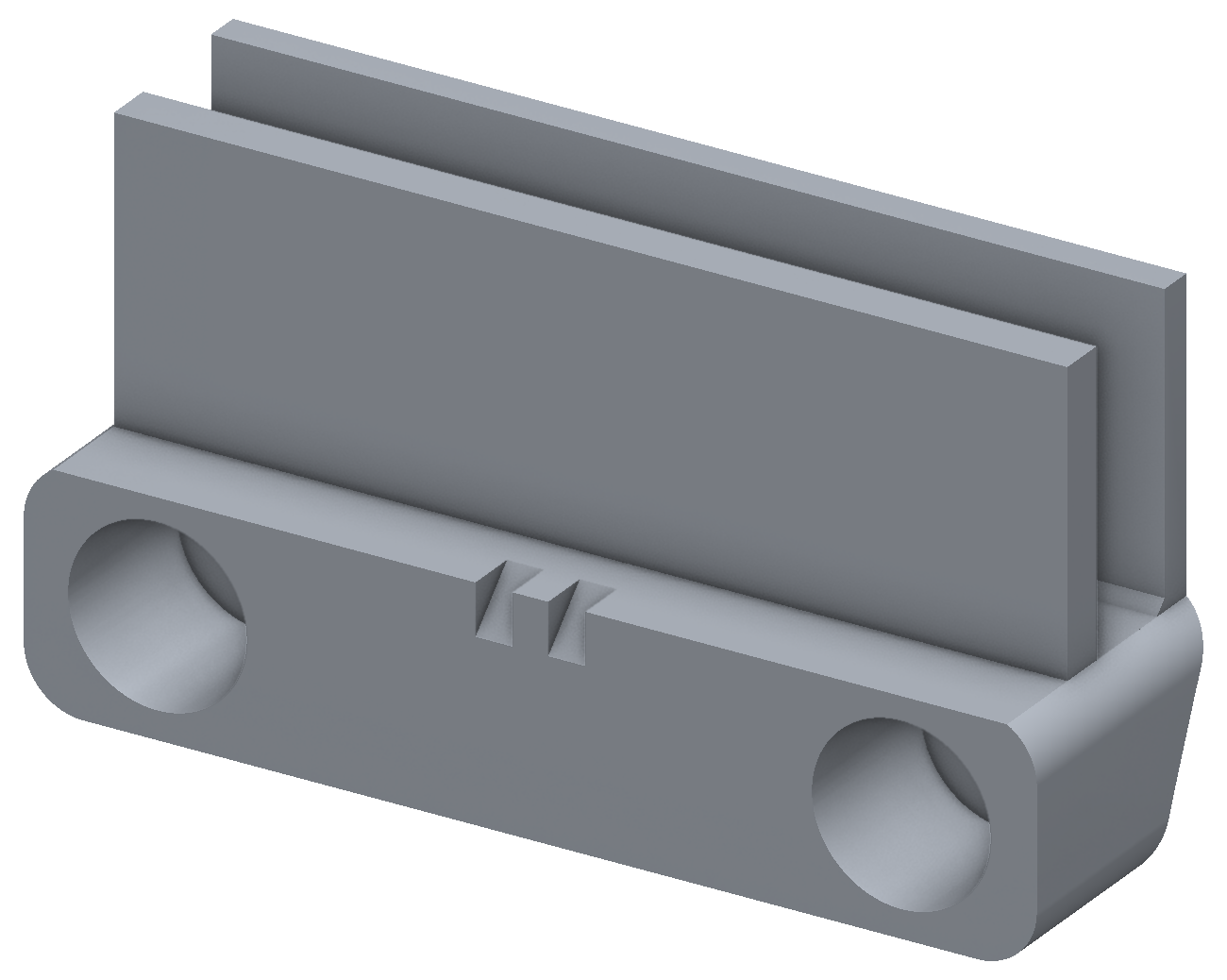}};
    \end{scope}
    \draw[mountred!90,line width=1pt,rounded corners=3pt]
      (.477,0) rectangle (1,.418);
    \node[fill=white,text=mountred,font=\normalfont\footnotesize\bfseries,
      inner xsep=3pt,inner ysep=1pt] at (.7385,.418) {Chest mount};
    \draw[white,line width=2pt] (.241,.167) circle[radius=.05];
    \draw[mountred,line width=1pt] (.241,.167) circle[radius=.05];
  \end{tikzpicture}
  \caption{The G1 during exploration (left) and the chest mount (right). The mount holds the iPhone in landscape orientation.}
  \label{fig:app-hardware}
\end{figure}

\subsection{Task and Environment Diversity}
\label{app:behavior-tasks}
We designed 25 tasks across 20 BEHAVIOR-1K scenes spanning
homes, offices, classrooms, and a hotel dining room
(Fig.~\ref{fig:app-task-diversity}). The tasks involve 74 object
categories (Fig.~\ref{fig:app-object-diversity}). Whether preparing
a guest room or sorting maintenance items in an office, the robot
must use the instruction and its surroundings to infer where
each object belongs.

Tables~\ref{tab:behavior-tasks-1} and~\ref{tab:behavior-tasks-2}
list all 25 tasks, their scenes and objects, and per-task scores
for Astra, Fable, and Opus.

\par\medskip
\noindent\begin{minipage}{\columnwidth}
  \centering
\begingroup
\newcommand{\hbObjectPanel}[2]{\begin{minipage}[t]{.237\linewidth}
    \centering
    \begin{tikzpicture}[x=\linewidth,y=\linewidth,inner sep=0pt]
      \begin{scope}
        \clip[rounded corners=1.5pt] (0,0) rectangle (1,.75);
        \node[anchor=south west] at (0,0)
          {#1};
      \end{scope}
    \end{tikzpicture}
    \par\vspace{1pt}{\footnotesize #2}
  \end{minipage}}
\hbObjectPanel{\includegraphics[width=\linewidth,trim={150bp 79bp 150bp 80bp},clip]{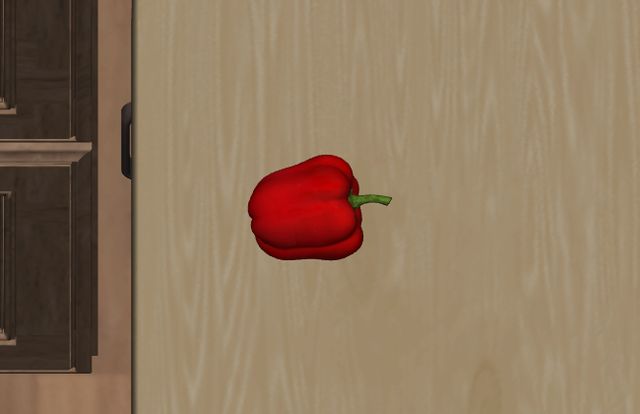}}{Bell pepper}\hfill
\hbObjectPanel{\includegraphics[width=\linewidth,trim={150bp 79bp 150bp 80bp},clip]{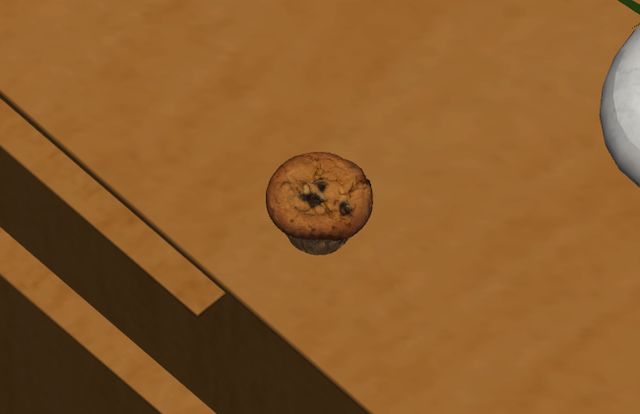}}{Cupcake}\hfill
\hbObjectPanel{\includegraphics[width=\linewidth,trim={150bp 79bp 150bp 80bp},clip]{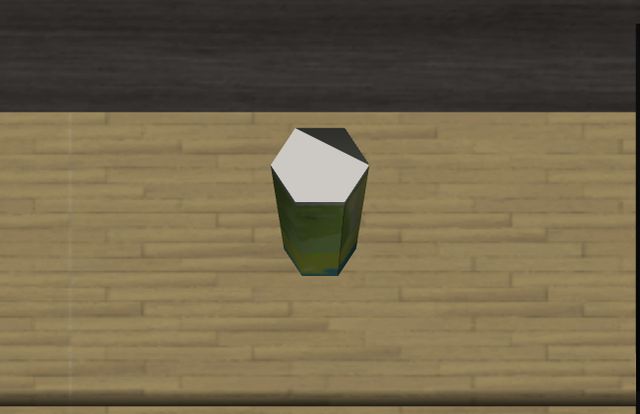}}{Juice carton}\hfill
\hbObjectPanel{\includegraphics[width=\linewidth,trim={150bp 79bp 150bp 80bp},clip]{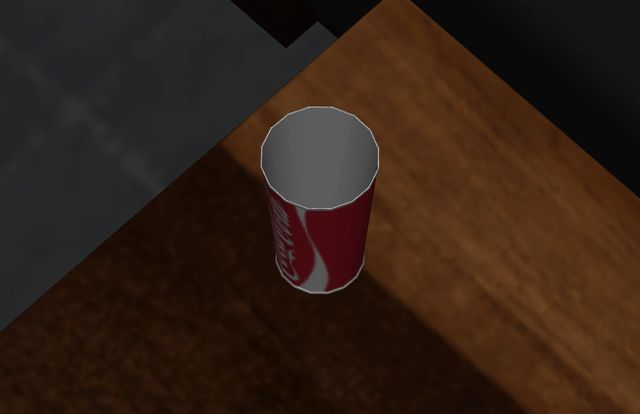}}{Soda cup}\par\vspace{7pt}
\hbObjectPanel{\includegraphics[width=\linewidth,trim={150bp 79bp 150bp 80bp},clip]{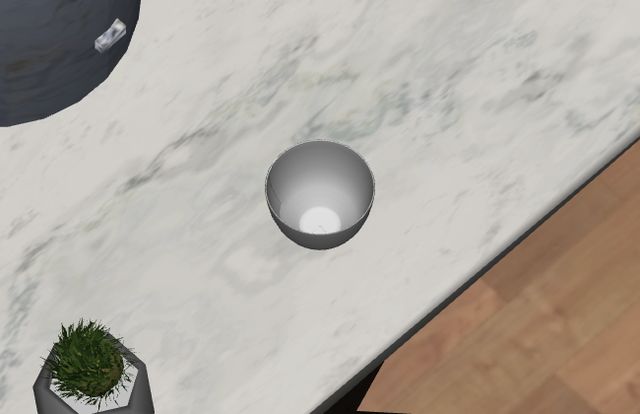}}{Teacup}\hfill
\hbObjectPanel{\includegraphics[width=\linewidth,trim={170bp 109bp 170bp 80bp},clip]{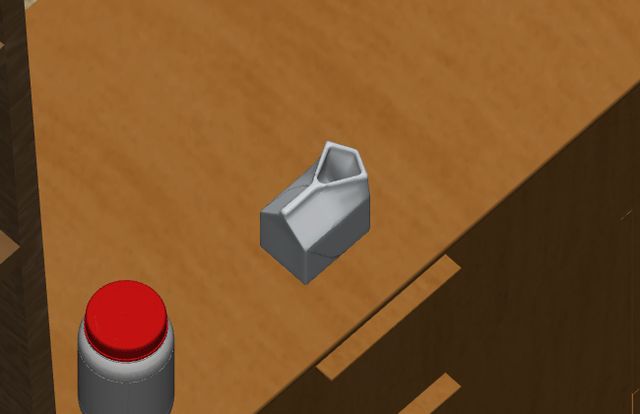}}{Cream pitcher}\hfill
\hbObjectPanel{\includegraphics[width=\linewidth,trim={150bp 79bp 150bp 80bp},clip]{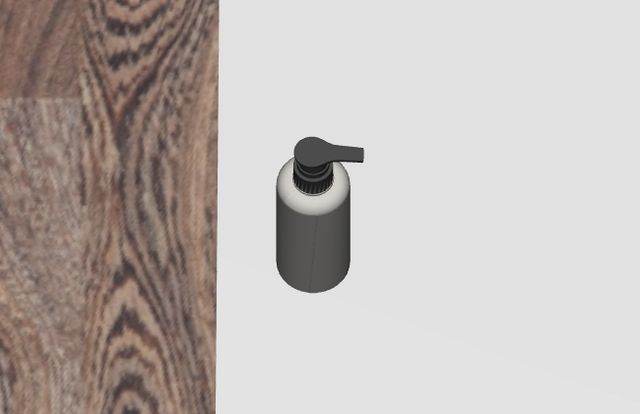}}{Soap dispenser}\hfill
\hbObjectPanel{\includegraphics[width=\linewidth,trim={150bp 79bp 150bp 80bp},clip]{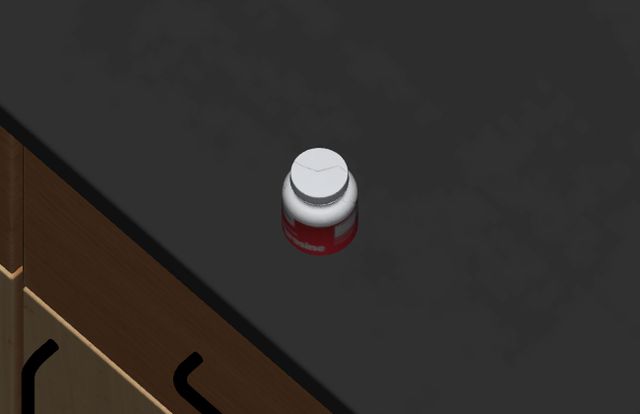}}{Medicine bottle}\par\vspace{7pt}
\hbObjectPanel{\includegraphics[width=\linewidth,trim={150bp 79bp 150bp 80bp},clip]{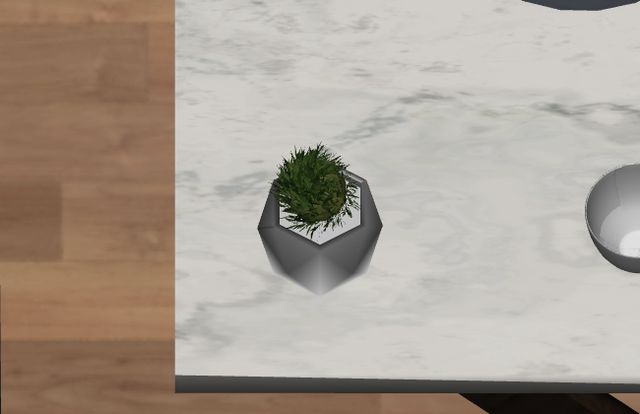}}{Potted plant}\hfill
\hbObjectPanel{\includegraphics[width=\linewidth,trim={150bp 79bp 150bp 80bp},clip]{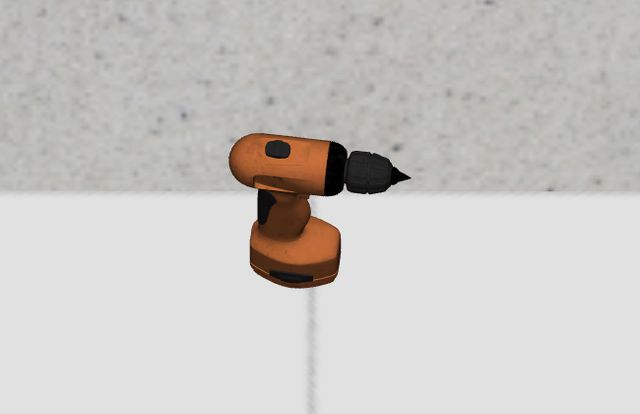}}{Drill}\hfill
\hbObjectPanel{\includegraphics[width=\linewidth,trim={150bp 79bp 150bp 80bp},clip]{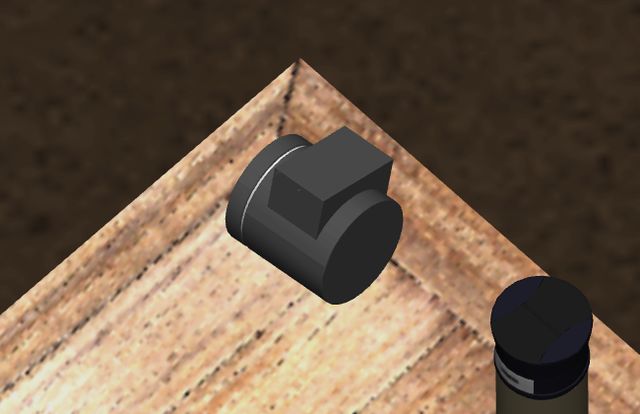}}{Spotlight}\hfill
\hbObjectPanel{\includegraphics[width=\linewidth,trim={150bp 79bp 150bp 80bp},clip]{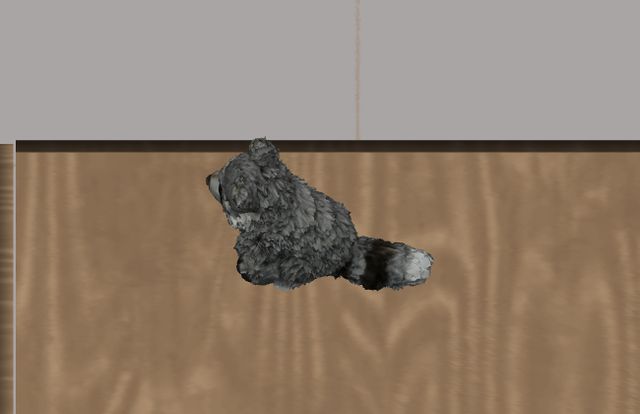}}{Toy figure}\par\vspace{7pt}
\endgroup
  \captionof{figure}{Sample objects from the BEHAVIOR-1K tasks (not to scale).}
  \label{fig:app-object-diversity}
\end{minipage}\par

\newpage
\subsection{Comparison with Human Handheld Video}
We compare \method's reconstruction with one built from handheld
video recorded by a human in the same kitchen.
Both reconstructions capture the island and counters, but the
handheld baseline distorts the kitchen's overall layout.
\method more faithfully preserves the spatial arrangement
visible in the G1's LiDAR map (Fig.~\ref{fig:app-layout}).

\par\medskip
\noindent\begin{minipage}{\columnwidth}
  \centering
\begingroup
\definecolor{hbComparisonRed}{HTML}{8C1515}
\newcommand{\hbOurs}{\textcolor{hbComparisonRed}{\textbf{HomeBody (Ours)}}}
\newcommand{\hbPair}[2]{\makebox[.485\linewidth]{\strut #1}\hfill\makebox[.485\linewidth]{\strut #2}\par}
\centering\footnotesize
\hbPair{\hbOurs}{Human Handheld Video Baseline}\vspace{3pt}
\includegraphics[width=.485\linewidth,trim={0 41bp 0 41bp},clip]{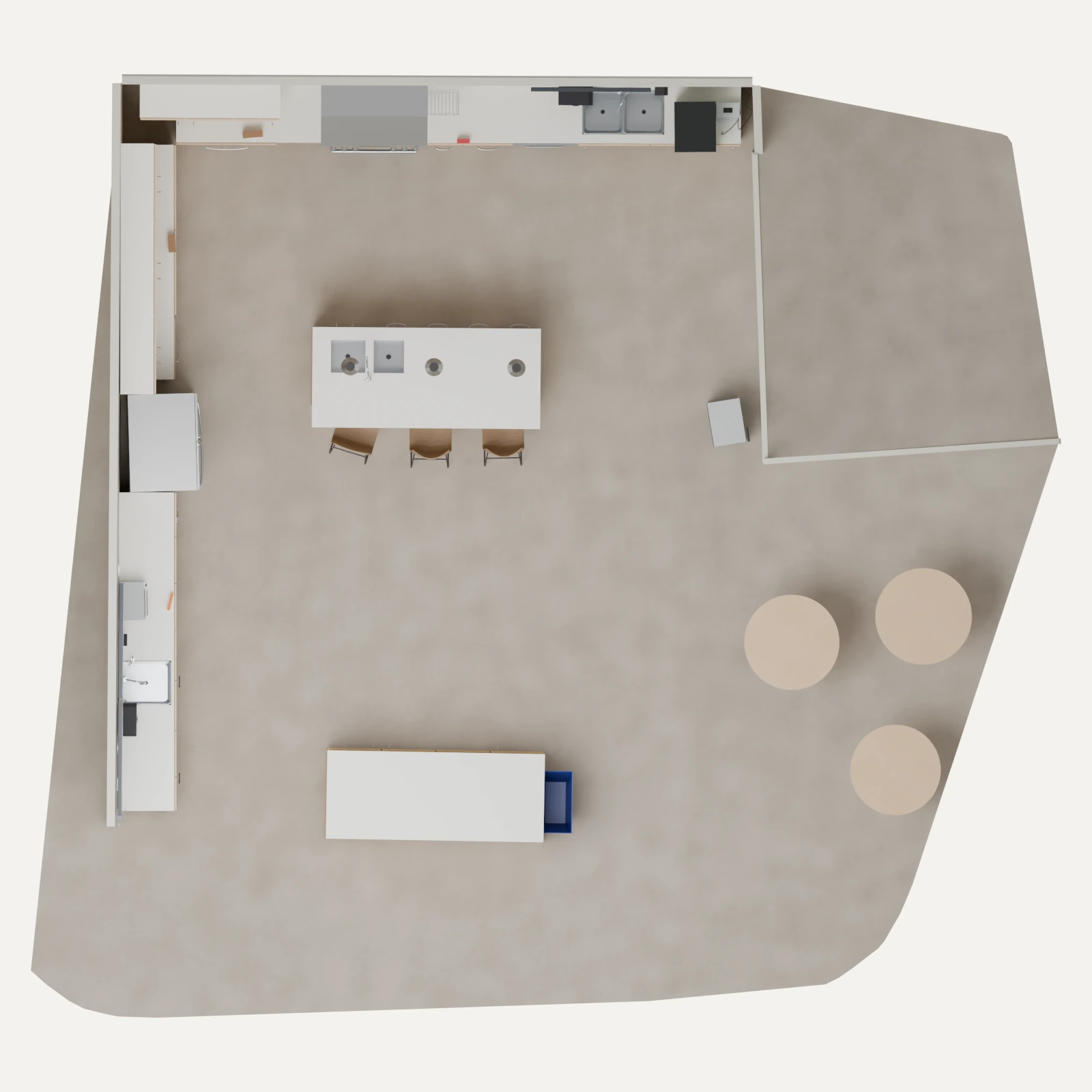}\hfill
\includegraphics[width=.485\linewidth,trim={0 0 0 82bp},clip]{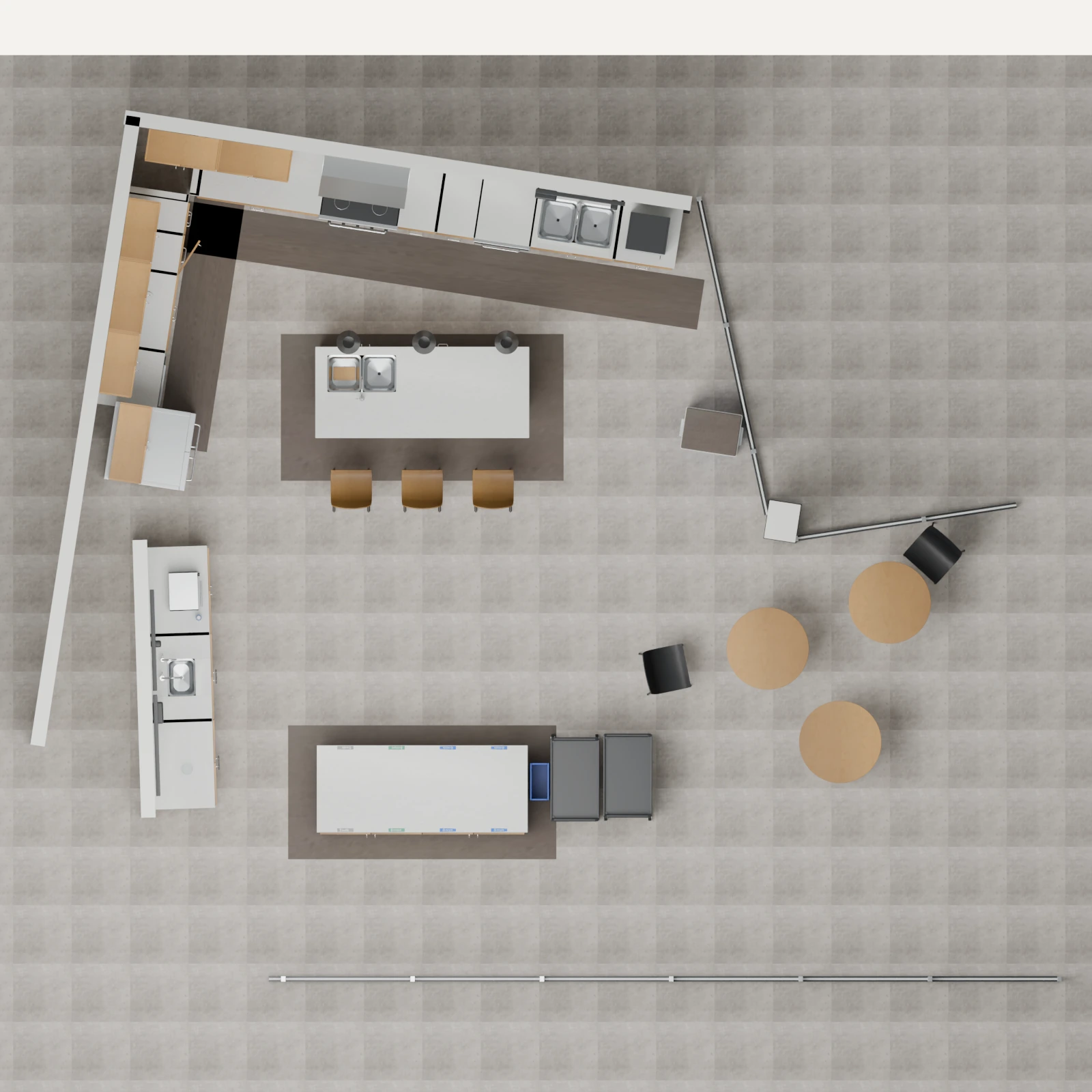}\par\vspace{7pt}
\includegraphics[width=.405\linewidth]{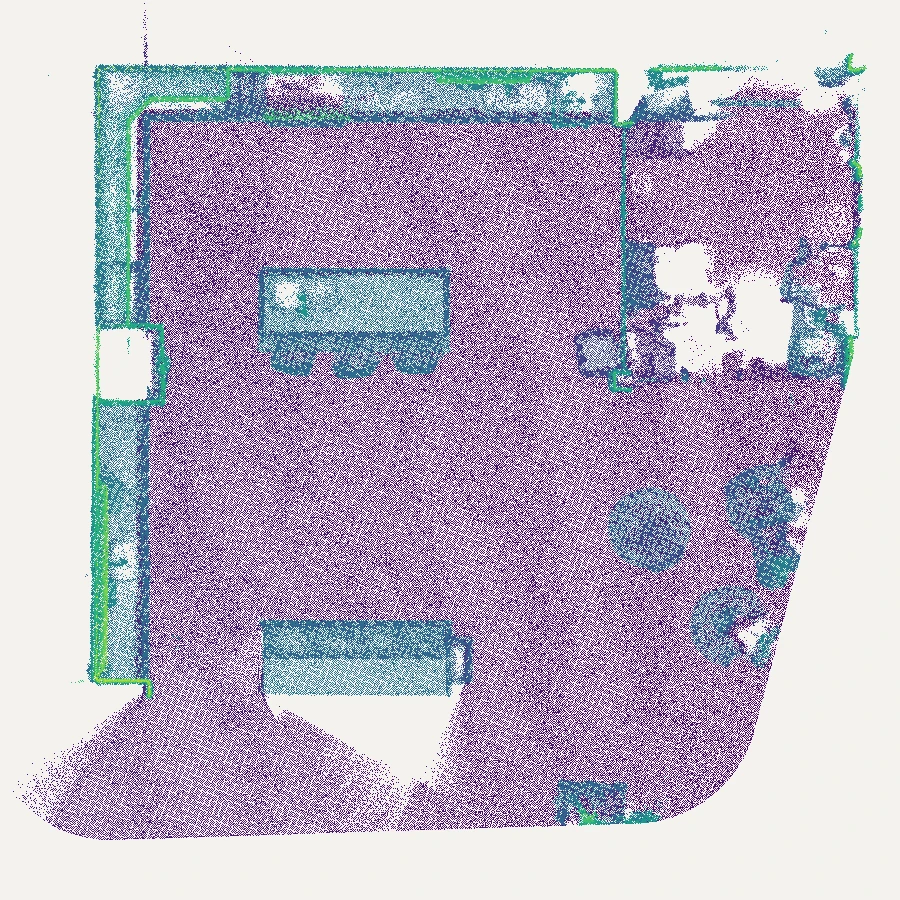}\par\vspace{3pt}
\strut LiDAR/SLAM Input from Exploration\par
\endgroup
  \setlength{\abovecaptionskip}{7pt}
  \captionof{figure}{\textbf{Real2Sim comparison.} The LiDAR map below the two
  reconstructions comes from the G1's initial exploration of the kitchen.}
  \label{fig:app-layout}
\end{minipage}\par

\subsection{Extending HomeBody}
\label{app:extending}
\begingroup
\renewcommand{\ttdefault}{cmtt}
Each new skill expands the VLM's action vocabulary, allowing it
to combine new and existing skills to perform a wider range of tasks.
Each skill module describes its purpose and inputs, declares the robot
commands it needs and the failures it can report, and implements
\texttt{prepare} and \texttt{execute} routines. Adding the module's name
to \texttt{SKILLS} in \texttt{skills/registry.py} makes its description
available to the VLM. Developers can also remove entries to choose the
skills available at deployment.

The released \href{https://github.com/Stanford-TML/homebody/blob/main/src/homebody/skills/pick.py}{\texttt{pick.py}}
module illustrates this interface. The VLM selects a hand and a point
on the object in the camera image. The skill plans a grasp from
observations, executes it through the shared \texttt{Robot} interface,
and returns a status code and message for the VLM's next decision.

A shared skill interface lets developers test new skills and task
sequences in simulation without the cost of running each trial
on the physical G1.
In both settings, \method logs each skill call, its inputs, and its
outcome. If a task fails, developers can check which skill and
target the VLM chose and whether the robot executed the skill
successfully.
\par\endgroup

\onecolumn
\noindent\begin{minipage}[c]{\dimexpr(\textwidth-\columnsep)/2\relax}
  \setlength{\parindent}{1em}
  \subsection{Real-World Evaluation of Picking and Placing}
  \label{app:pick-place-objects}
  We run 21 trials per skill on the G1 using the seven household
  objects shown in Fig.~\ref{fig:app-pick-place-objects}. The objects
  vary in shape and rigidity, from a rectangular juice carton and
  a cylindrical soup can to a flexible bag of coffee.

  We vary the object's position on the table for picking and the
  target plate's position for placing. Each placement trial starts
  with the object in hand so we can score the two skills
  independently (Table~\ref{tab:skill-success}).
\end{minipage}\hfill
\begin{minipage}[c]{\dimexpr(\textwidth-\columnsep)/2\relax}
  \centering
  \includegraphics[width=.75\linewidth]{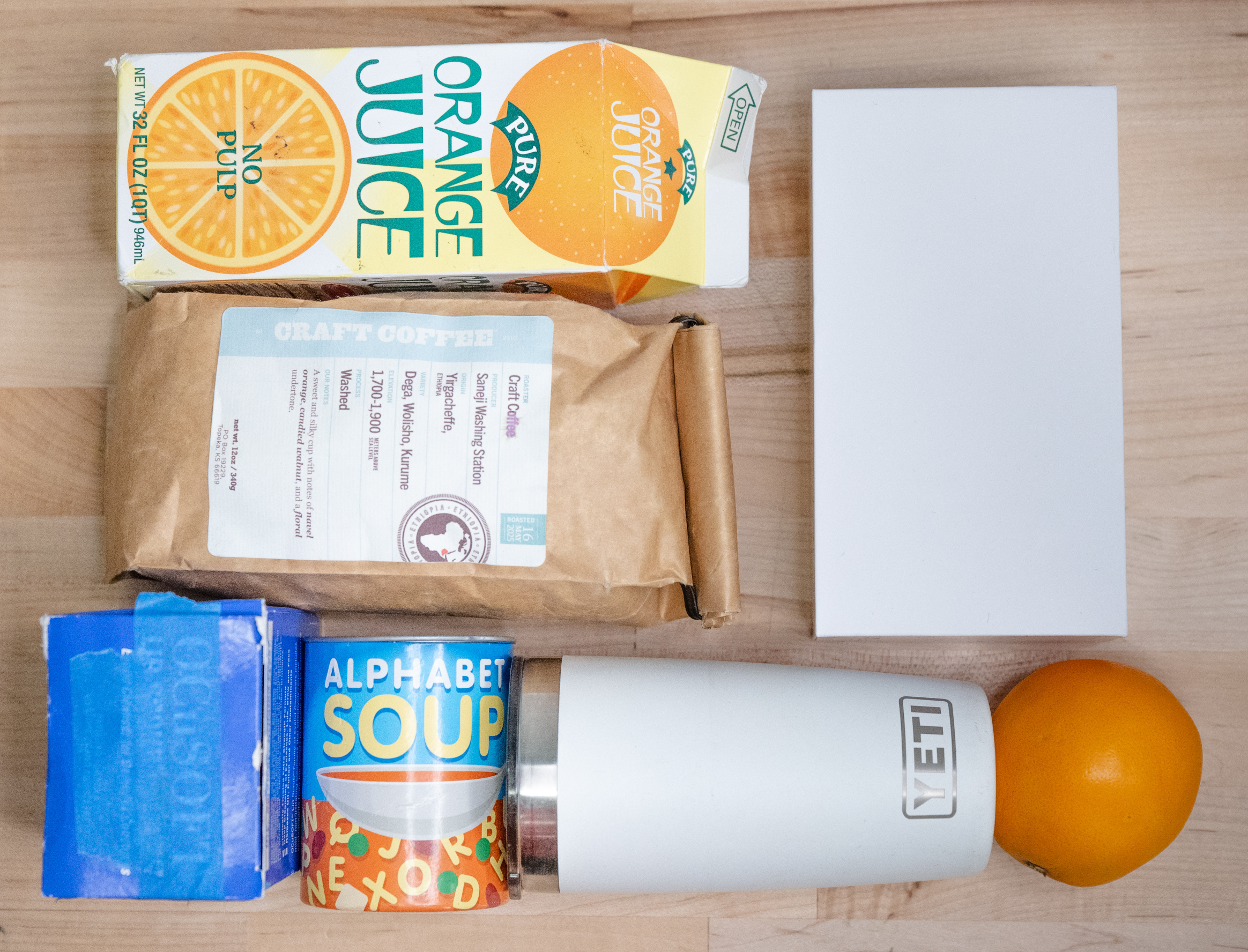}
  \captionof{figure}{Objects used to evaluate picking and placing on the G1.}
  \label{fig:app-pick-place-objects}
\end{minipage}\par\bigskip

\noindent\begin{minipage}{\textwidth}
  \captionof{table}{Tasks in BEHAVIOR-1K scenes (1/2). Bold indicates that all three objects reached their destinations.}
  \label{tab:behavior-tasks-1}
  \centering\small
\begingroup
\setlength{\tabcolsep}{3pt}
\renewcommand{\arraystretch}{1.06}
\newcommand{\hbTaskCell}[2]{\parbox[c]{#1\linewidth}{\raggedright #2\strut}}
\begin{tabular*}{\linewidth}{@{\extracolsep{\fill}}lllccc@{}}
\toprule
 & & & \multicolumn{3}{c@{}}{Correct placements (of 3)} \\
\cmidrule(l){4-6}
\textbf{Scene} & \textbf{Task} & \textbf{Simulated objects} & \shortstack{\textbf{GPT-6}\\\textbf{Astra}} &
\shortstack{\textbf{Claude}\\\textbf{Fable 5.2}} &
\shortstack{\textbf{Claude}\\\textbf{Opus 5.5}} \\
\midrule
\hbTaskCell{.17}{Benevolence 1} &
\hbTaskCell{.325}{Put misplaced kitchen items back where they are used.} &
\hbTaskCell{.23}{Jar of mayonnaise\par Jar of bath salt\par Box of baking soda} &
\textbf{3} & \textbf{3} & 2 \\
\addlinespace[8pt]
\hbTaskCell{.17}{School computer lab and infirmary} &
\hbTaskCell{.325}{Distribute food samples to each team for a lesson on food labels.} &
\hbTaskCell{.23}{Box of granola bars\par Can of corn\par Can of beans} &
\textbf{3} & 1 & \textbf{3} \\
\addlinespace[8pt]
\hbTaskCell{.17}{Pomaria 0} &
\hbTaskCell{.325}{Prepare the office for Dad's morning routine.} &
\hbTaskCell{.23}{Carafe\par Bottle of supplements\par Cream pitcher} &
\textbf{3} & \textbf{3} & \textbf{3} \\
\addlinespace[8pt]
\hbTaskCell{.17}{Ihlen 1} &
\hbTaskCell{.325}{Set up for cocktails and put misplaced items away.} &
\hbTaskCell{.23}{Fire sprinkler\par Shaker\par Jigger} &
2 & \textbf{3} & 1 \\
\addlinespace[8pt]
\hbTaskCell{.17}{Wainscott 0} &
\hbTaskCell{.325}{Tidy the living room before Grandma visits.} &
\hbTaskCell{.23}{Teacup\par Potted plant\par Bottle of cologne} &
\textbf{3} & \textbf{3} & \textbf{3} \\
\addlinespace[8pt]
\hbTaskCell{.17}{Wainscott 1} &
\hbTaskCell{.325}{Prepare the guest room for a sister and baby.} &
\hbTaskCell{.23}{Dip candle\par Picture frame\par Jar of baby food} &
\textbf{3} & \textbf{3} & \textbf{3} \\
\addlinespace[8pt]
\hbTaskCell{.17}{Beechwood 0} &
\hbTaskCell{.325}{Clear the office workspace before a video call.} &
\hbTaskCell{.23}{Coffee jar\par Apple\par Orange} &
\textbf{3} & \textbf{3} & \textbf{3} \\
\addlinespace[8pt]
\hbTaskCell{.17}{Merom 0} &
\hbTaskCell{.325}{Prepare the children's play shop and return borrowed items.} &
\hbTaskCell{.23}{Box of yogurt\par Carton of pineapple juice\par Tomato} &
2 & \textbf{3} & \textbf{3} \\
\addlinespace[8pt]
\hbTaskCell{.17}{School chemistry lab} &
\hbTaskCell{.325}{Prepare the chemistry lab for a lesson on food properties.} &
\hbTaskCell{.23}{Sesame seed jar\par Pizza sauce bottle\par Face cream bottle} &
\textbf{3} & \textbf{3} & \textbf{3} \\
\addlinespace[8pt]
\hbTaskCell{.17}{Pomaria 1} &
\hbTaskCell{.325}{Clear the breakfast table and put items away.} &
\hbTaskCell{.23}{Bottle of pesto\par Bottle of perfume\par Sage shaker} &
\textbf{3} & 2 & 1 \\
\addlinespace[8pt]
\hbTaskCell{.17}{Rs} &
\hbTaskCell{.325}{Reset the living area before a dinner guest arrives.} &
\hbTaskCell{.23}{Pomegranate\par Cupcake\par Battery} &
1 & 2 & \textbf{3} \\
\bottomrule
\end{tabular*}
\endgroup
\end{minipage}

\begin{table}[!tp]
  \caption{Tasks in BEHAVIOR-1K scenes (2/2). Bold indicates that all three objects reached their destinations.}
  \label{tab:behavior-tasks-2}
  \centering\small
\begingroup
\setlength{\tabcolsep}{3pt}
\renewcommand{\arraystretch}{1.06}
\newcommand{\hbTaskCell}[2]{\parbox[c]{#1\linewidth}{\raggedright #2\strut}}
\begin{tabular*}{\linewidth}{@{\extracolsep{\fill}}lllccc@{}}
\toprule
 & & & \multicolumn{3}{c@{}}{Correct placements (of 3)} \\
\cmidrule(l){4-6}
\textbf{Scene} & \textbf{Task} & \textbf{Simulated objects} & \shortstack{\textbf{GPT-6}\\\textbf{Astra}} &
\shortstack{\textbf{Claude}\\\textbf{Fable 5.2}} &
\shortstack{\textbf{Claude}\\\textbf{Opus 5.5}} \\
\midrule
\hbTaskCell{.17}{Single-floor house} &
\hbTaskCell{.325}{Clear the dining room and return items to the kitchen.} &
\hbTaskCell{.23}{Teacup\par Soap dispenser\par Canteen} &
2 & 2 & \textbf{3} \\
\addlinespace[8pt]
\hbTaskCell{.17}{Wainscott 0} &
\hbTaskCell{.325}{Prepare the kitchen for dinner and clear the dining table.} &
\hbTaskCell{.23}{Bell pepper\par Bottle of poppy seeds\par Bottle of tomato paste} &
\textbf{3} & 2 & 2 \\
\addlinespace[8pt]
\hbTaskCell{.17}{Beechwood 0} &
\hbTaskCell{.325}{Prepare for letter writing, shopping collection, and baking.} &
\hbTaskCell{.23}{Ink bottle\par Box of baking mix\par Beaker} &
\textbf{3} & \textbf{3} & \textbf{3} \\
\addlinespace[8pt]
\hbTaskCell{.17}{Merom 1} &
\hbTaskCell{.325}{Clear kitchen workspaces before cooking.} &
\hbTaskCell{.23}{Box of almond milk\par Bottle of vinegar\par Toy figure} &
\textbf{3} & \textbf{3} & \textbf{3} \\
\addlinespace[8pt]
\hbTaskCell{.17}{Single-floor house} &
\hbTaskCell{.325}{Separate dinner ingredients from spare pantry items.} &
\hbTaskCell{.23}{Jar of peppercorns\par Jar of orange sauce\par Can of tomatoes} &
\textbf{3} & \textbf{3} & \textbf{3} \\
\addlinespace[8pt]
\hbTaskCell{.17}{Pomaria 2} &
\hbTaskCell{.325}{Clear the tiler's workspace and put temporarily stored food away.} &
\hbTaskCell{.23}{Can of oatmeal\par Jar of kidney beans\par Can of tomato paste} &
\textbf{3} & 2 & 2 \\
\addlinespace[8pt]
\hbTaskCell{.17}{Office with vending machine} &
\hbTaskCell{.325}{Sort maintenance items before the facilities team arrives.} &
\hbTaskCell{.23}{Cordless drill\par Bottle of paint remover\par Bottle of lighter fluid} &
\textbf{3} & \textbf{3} & \textbf{3} \\
\addlinespace[8pt]
\hbTaskCell{.17}{Wainscott 1} &
\hbTaskCell{.325}{Organize the playroom and office before a camping trip.} &
\hbTaskCell{.23}{Box of sanitary napkins\par Toilet paper\par Box of cereal} &
2 & \textbf{3} & \textbf{3} \\
\addlinespace[8pt]
\hbTaskCell{.17}{Large office} &
\hbTaskCell{.325}{Return mixed-up break-room items to their places.} &
\hbTaskCell{.23}{Jar of pepper seasoning\par Can of coffee\par Bottle of tea leaves} &
\textbf{3} & \textbf{3} & 2 \\
\addlinespace[8pt]
\hbTaskCell{.17}{School geography classroom} &
\hbTaskCell{.325}{Return project samples to the right geography desks.} &
\hbTaskCell{.23}{Box of cane sugar\par Bottle of barbecue sauce\par Baby bottle} &
\textbf{3} & \textbf{3} & \textbf{3} \\
\addlinespace[8pt]
\hbTaskCell{.17}{School biology lab} &
\hbTaskCell{.325}{Set out each group's materials for biology practicals.} &
\hbTaskCell{.23}{Bottle of medicine\par Bottle of alcohol\par Jar of turmeric} &
2 & \textbf{3} & \textbf{3} \\
\addlinespace[8pt]
\hbTaskCell{.17}{Office with bicycle} &
\hbTaskCell{.325}{Return personal and shared items to the right office desks.} &
\hbTaskCell{.23}{Cumin shaker\par Jar of chilli powder\par Small black cylindrical spotlight} &
2 & 0 & 1 \\
\addlinespace[8pt]
\hbTaskCell{.17}{Hotel dining room} &
\hbTaskCell{.325}{Set up for Sunday brunch in the hotel dining room.} &
\hbTaskCell{.23}{Soda cup\par Jar of jelly\par Jar of clove} &
\textbf{3} & \textbf{3} & \textbf{3} \\
\addlinespace[8pt]
\hbTaskCell{.17}{School chemistry lab} &
\hbTaskCell{.325}{Prepare the lab for pupils' food-preservation projects.} &
\hbTaskCell{.23}{Sardine can\par Turkey leg\par Paprika shaker} &
\textbf{3} & \textbf{3} & \textbf{3} \\
\bottomrule
\end{tabular*}
\endgroup
\end{table}

\endgroup

\end{document}